\documentclass[journal,comsoc]{IEEEtran}
\usepackage[T1]{fontenc}% optional T1 font encoding
\usepackage{cite}

\ifCLASSINFOpdf
   \usepackage[pdftex]{graphicx}
\else
   \usepackage[dvips]{graphicx}
\fi

\usepackage{amsmath}
\usepackage[cmintegrals]{newtxmath}

\usepackage[numbers]{natbib}
\usepackage{booktabs}
\usepackage{multirow}
\usepackage{multicol}
\usepackage{amsmath}
\usepackage{algpseudocode}
\usepackage{mathtools}
\usepackage[linesnumbered,ruled,vlined]{algorithm2e}

\mathchardef\mhyphen="2D

\begin{document}
\title{Progressive Feature and Knowledge Evolution for Continuous Understanding of Complex Open Worlds by Autonomous Robots}

\author{Hong~Su
% <-this % stops a space
\IEEEcompsocitemizethanks{\IEEEcompsocthanksitem H. Su is with the School of Computer Science, Chengdu University of Information Technology, Chengdu, China.\\
 E-mail: suguest@126.com. \\
\protect\\
}% <-this % stops an unwanted space
\thanks{}}

\markboth{Journal of \LaTeX\ Class Files,~Vol.~14, No.~8, August~2015}%
{Shell \MakeLowercase{\textit{et al.}}: Bare Demo of IEEEtran.cls for IEEE Communications Society Journals}
% * Note that you probably will NOT want to include the author's *
% * name in the headers of peer review papers.                   *
% You can use \IFCLASSOPTIONpeerreview for conditional compilation here if

\maketitle

\begin{abstract}
Continuous understanding of complex external worlds is essential for autonomous robots to expand their knowledge and improve their capabilities beyond immediate tasks. However, existing learning approaches primarily focus on predefined tasks or feature spaces, making it difficult to progressively deepen understanding even in relatively stable environments. This paper proposes a Progressive Feature and Knowledge Evolution (PFKE) framework that integrates large language model reasoning with small-model learning. Through continuous interaction and spatiotemporal exploration, robots progressively discover new features and develop knowledge through replacement, composition, and refinement. By autonomously identifying applicability conditions, robots develop increasingly specific knowledge while preserving previously acquired understanding. Newly acquired knowledge is propagated to historical experiences, analogous objects, and future tasks, while limitations encountered during propagation stimulate further knowledge evolution. Knowledge application, multi-feature cross-verification, provisional learning, and knowledge-assisted small-model training further support continuous understanding. Experimental results show that PFKE increases average accuracy in knowledge-refinement scenarios from 79.79\% to 92.25\%, improves conditional-object recognition accuracy from 49.06\% to 85.26\%, and reduces retrospective search operations by 86.36\% compared with indexed periodic review.
\end{abstract}


\IEEEpeerreviewmaketitle

\section{Introduction}
\label{sec:introduction}

Autonomous robots operating in open environments need to continuously develop their understanding of the external world rather than rely exclusively on knowledge acquired before deployment. This requirement arises not only from environmental changes but also from the intrinsic complexity of the world: even a relatively stable environment contains objects, properties, functions, and relationships that cannot generally be exhaustively understood through an initial period of learning. Spatial diversity and temporal evolution further introduce previously unobserved phenomena and new conditions under which established knowledge may cease to be applicable. For example, a robot may initially recognize a USB interface from its appearance, subsequently discover its charging or data-transfer function, and later investigate relationships between its function and surrounding devices. Competence in recognizing the interface does not imply that the robot has fully understood it. Continuous understanding is therefore important not only for improving current task performance but also for discovering knowledge whose relevance to future activities may not yet be known.

However, existing learning and reasoning approaches address different aspects of this problem without necessarily supporting the entire process of continuous knowledge development. Continual learning preserves acquired capabilities while accommodating new tasks or data distributions \cite{wang2024continual}, and open-world recognition and concept drift adaptation enable systems to respond to unfamiliar categories and changing regularities \cite{bendale2015openworld,gama2014drift}. Nevertheless, successful adaptation to a task does not by itself motivate the discovery of additional properties of already recognizable objects. Active perception and feature acquisition improve access to informative observations \cite{bajcsy2018active,shim2018acquisition}, while curiosity-driven exploration encourages investigation beyond immediate task rewards \cite{pathak2017curiosity}. Symbolic learning and LLM-assisted feature construction provide mechanisms for developing interpretable hypotheses \cite{cropper2021failures,han2024featllm}, and experiential learning in LLM agents enables previous discoveries to benefit later activities \cite{shinn2023reflexion,zhao2024expel,wang2024voyager}. Although these approaches provide valuable components, a remaining challenge is to connect the progressive acquisition of previously unrecognized features with evidence-based knowledge evolution, the discovery of local applicability conditions, and the repeated development and propagation of knowledge across experiences. In particular, acquiring more knowledge does not necessarily improve understanding if new relations are applied outside their valid contexts or replace useful prior knowledge indiscriminately.

In this paper, we propose a Progressive Feature and Knowledge Evolution (PFKE) framework that integrates large language model (LLM) reasoning, bounded symbolic search, and small-model learning to support continuous understanding through environmental interaction. Instead of requiring all relevant features to be identified before learning begins, PFKE allows a robot to learn and apply initially accessible features and subsequently discover, replace, or combine them through spatial and temporal extensions of observation. Investigation can arise from prediction failures, uncertainty, or opportunities to discover new aspects even when current predictions are correct. When existing knowledge is insufficient for particular entities, the robot investigates the corresponding experiences to discover more specific applicability conditions and predictive relations. Independently validated relations are organized within an evolving structure of knowledge regions, in which knowledge selection and maintenance are performed according to local evidence. Consequently, more precise knowledge can be developed for special cases without unnecessarily discarding reliable knowledge for other cases.

PFKE further propagates newly acquired knowledge to relevant historical experiences, analogous objects, and newly introduced tasks. Propagation does not merely reuse a previously learned relation: counterexamples and additional observations can motivate its evolution, and the resulting validated knowledge can become a source for subsequent propagation. The framework distinguishes knowledge used for current prediction, further investigation, and small-model learning, enabling acquired knowledge to support incremental feature expansion and the generation of evidence-supported learning materials. Complementary observations can assist knowledge application, while provisional hypotheses remain subject to subsequent validation as the robot continues its activities. Together, these mechanisms form a continuous interaction--discovery--learning cycle through which the robot can expand the scope, deepen the content, and improve the organization of its understanding.

The main contributions of this paper are summarized as follows:
\begin{itemize}
    \item We propose a continuous knowledge-development framework that treats both the feature representation and its associated knowledge as evolving products of environmental interaction. It connects spatiotemporal exploration, progressive feature discovery, knowledge evolution, and small-model learning, rather than assuming a complete feature representation at initialization.
    \item We develop a progressive knowledge refinement mechanism that discovers context-dependent applicability conditions and recursively constructs more specific knowledge regions. By separating the organization of applicability regions from the maintenance of predictive relations, the mechanism supports local knowledge improvement while preserving valid knowledge in unaffected regions.
    \item We integrate retrospective and recursive knowledge propagation with knowledge-assisted continual learning. Newly validated relations can support the reinterpretation of historical experiences and the recognition of analogous objects, and limitations encountered during propagation can initiate further evolution. Relevant acquired knowledge can also facilitate learning for tasks that were not specified when it was obtained.
\end{itemize}

The remainder of this paper is organized as follows. Section~\ref{sec:related_work} reviews related research. Section~\ref{sec:model} presents the PFKE framework and its knowledge-development mechanisms. Section~\ref{sec:verification} describes the experimental settings, comparative results, component analysis, and limitations. Finally, the conclusion summarizes the findings and discusses future research directions.

\section{Related Work}
\label{sec:related_work}

\subsection{Continual Learning and Open-World Recognition}

Continual learning addresses the problem of acquiring new capabilities from sequential experience while retaining previously learned knowledge. Representative approaches employ experience replay, parameter regularization, knowledge distillation, and architectural expansion to balance stability and plasticity \cite{wang2024continual}. For example, Learning without Forgetting preserves the responses of an existing model while learning new tasks, without requiring access to the original training data \cite{li2018lwf}. These approaches enable models to accommodate new tasks or data distributions and reduce catastrophic forgetting. However, their principal concern is the retention and improvement of predictive capabilities. In many commonly studied settings, the learning objective and the observation interface are specified in advance, even when task boundaries or class identities are unknown. Consequently, maintaining satisfactory performance does not necessarily lead an agent to investigate additional properties of an already recognizable object.

Open-world recognition extends conventional classification by allowing a system to encounter unknown categories and subsequently incorporate them into its recognition model \cite{bendale2015openworld}. This is particularly important for autonomous robots because the objects encountered during deployment cannot always be enumerated before training. Concept drift adaptation addresses a complementary problem: the statistical relationships underlying predictions may change over time, requiring detection and adaptation \cite{gama2014drift}. Both research directions provide useful mechanisms for responding to novelty and environmental change. Nevertheless, an unchanged environment can also contain properties, functions, and contextual relationships that an agent has not yet discovered. Recognizing an unknown category or adapting to a changed distribution does not by itself specify how the agent should investigate these additional aspects or determine the conditions under which its existing knowledge remains valid.

PFKE shares the objective of preserving earlier capabilities while developing new ones, but distinguishes task competence from the completeness of understanding. Its learning subjects include not only new categories and prediction tasks, but also newly recognized features, relationships, and applicability conditions. A previously successful prediction does not terminate investigation, and a newly discovered exception does not necessarily invalidate knowledge in unaffected contexts. Instead of relying exclusively on changes to model parameters, PFKE maintains explicit, independently validated knowledge and uses it to guide further exploration and small-model learning. Thus, continual learning provides a mechanism for accumulating predictive competence, whereas PFKE additionally addresses the development and organization of the knowledge that supports such competence.

\subsection{Active Perception, Exploration, and Feature Discovery}

Active perception emphasizes the interaction between perception and action rather than treating sensory observations as fixed inputs. By controlling observation conditions, an agent can acquire information that is unavailable from its initial position or sensing configuration \cite{bajcsy2018active}. Cost-sensitive active feature acquisition further integrates observation selection with prediction. Shim et al. jointly learn a classifier and an acquisition policy that determines whether to obtain another feature or produce a prediction \cite{shim2018acquisition}. These methods can improve the information available for recognition while avoiding unnecessary sensing costs. However, selecting informative observations from an established acquisition interface is not identical to discovering a new semantic relationship or deciding that a previously unexamined property should become a learning subject.

Exploration driven by intrinsic motivation provides another way to obtain knowledge beyond immediate task requirements. Curiosity-driven learning, for example, uses the difficulty of predicting action consequences as an intrinsic reward, allowing agents to explore environments where external rewards are sparse \cite{pathak2017curiosity}. Such approaches demonstrate the value of investigation without immediate task rewards, but a prediction error or novelty signal alone does not identify which semantic property has been discovered, whether it is reliable in different contexts, or how it should be incorporated into reusable knowledge. Complementarily, language-model-based feature engineering can exploit semantic prior knowledge to propose interpretable features. FeatLLM generates features for few-shot tabular prediction and uses a downstream learner to exploit them \cite{han2024featllm}. Its advantage is that feature construction need not rely exclusively on manually designed transformations; its setting, however, centers on available tabular data rather than the ongoing acquisition of spatial and temporal evidence by an embodied agent.

PFKE combines these perspectives by treating spatiotemporal exploration as both an information acquisition mechanism and a source of new learning subjects. A robot can inspect a surrounding region, obtain a different view, wait for a delayed observation, or combine observations to investigate a hypothesized relationship. It can begin learning with an initially available feature and later replace, complement, or combine it with newly discovered features. Moreover, exploratory activity is not restricted to failures of current predictions. Compared with conventional active feature acquisition, the distinctive concern is the continued development of the semantic feature representation and its associated knowledge. Compared with curiosity-driven exploration, PFKE explicitly connects candidate discoveries to evidence validation and subsequent application. The current implementation uses a bounded set of observation actions and structured sensor records; autonomous invention of arbitrary physical sensing skills and general risk-sensitive observation policies remain beyond the present evaluation.

\subsection{Symbolic Knowledge Evolution and Context-Dependent Refinement}

Symbolic learning provides explicit representations of relationships that can be inspected, modified, and reused. Inductive logic programming (ILP), for instance, learns logical programs from examples and background knowledge. Cropper and Morel introduce learning from failures, in which unsuccessful hypotheses generate constraints that restrict subsequent program search \cite{cropper2021failures}. Such techniques are valuable for systematic rule revision, compositional reasoning, and reducing redundant exploration of the hypothesis space. Nevertheless, their effectiveness depends on the available predicates, background knowledge, hypothesis language, and examples. In an interactive open environment, some predicates may initially be unavailable or require additional observations, and relevant evidence may emerge only after earlier knowledge has already been deployed. These conditions motivate a mechanism that couples symbolic revision with ongoing evidence acquisition.

Recent work combines the semantic reasoning capabilities of LLMs with explicit symbolic representations. LLM-based Symbolic Programs construct interpretable decision rules by combining language-model-derived concepts with symbolic programs \cite{wang2025lsp}. RLIE integrates LLM rule generation, sparse logistic regression, and error-driven rule refinement, illustrating the importance of calibrated rule selection rather than merely inserting additional rules into prompts \cite{yang2026rlie}. These approaches improve interpretability and offer useful mechanisms for controlling the interaction among generated rules. Their reported learning settings, however, primarily concern inducing and refining rules for prediction from supplied datasets. PFKE considers the complementary lifelong setting in which observations, relevant semantic features, and the conditions governing existing rules may emerge progressively during interaction. A single aggregate measure of rule quality can also obscure the fact that a rule performs well in one context but poorly in another.

PFKE therefore separates the discovery of a predictive relationship from the discovery of its applicability conditions. When a rule fails systematically within a subset of its original domain, the agent can propose a more specific condition and a revised relationship, validate the candidate with newly acquired evidence, and retain suitable knowledge for the complementary region. Both regions can subsequently be refined, and the predictive rules associated with them can be independently selected or suspended. This approach is related to established symbolic specialization and rule revision rather than replacing them. Its distinguishing emphasis is the integration of progressive feature acquisition, recursive scope discovery, and dynamic regional knowledge maintenance within a continuing interaction process. Explicitly retaining multiple forms of knowledge also permits alternative or complementary evidence to be used for prediction and learning. The present implementation restricts symbolic search to bounded expressions and observable attributes; it does not establish unrestricted logical theory induction or universally reliable multi-feature cross-verification.

\subsection{Experiential Knowledge Reuse and LLM-Assisted Lifelong Agents}

Knowledge reuse has long been studied in transfer learning, analogical reasoning, and case-based reasoning. Transfer learning exploits related source-domain knowledge to improve target-domain learning and reduce the need for new training examples \cite{pan2010transfer}. Structure-mapping theory emphasizes the correspondence between relational structures rather than only superficial similarities \cite{gentner1983analogy}. Case-based reasoning retrieves previous cases, adapts their solutions, evaluates the results, and retains useful experience \cite{aamodt1994cbr}. These approaches provide foundations for transferring knowledge to unfamiliar objects and tasks. Their limitations arise when the available correspondence is incomplete, when the source relationship has exceptions in the target context, or when the feature required for adaptation has not yet been observed. Reuse without sufficient target evidence may introduce erroneous predictions, while indiscriminate review of historical cases may be costly. These issues are especially important when the agent's knowledge and observation capabilities continue to change.

LLM agents increasingly use accumulated experiences to improve their subsequent behavior. Reflexion converts task feedback into verbal reflections that inform later attempts \cite{shinn2023reflexion}, while ExpeL extracts reusable insights from trajectories and retrieves prior experiences without updating the underlying LLM parameters \cite{zhao2024expel}. A-Mem develops an adaptive memory organization mechanism in which new memories can create links and revise the representations of earlier memories \cite{xu2025amem}. These works demonstrate that historical experience can support reasoning, correction, and adaptation beyond simple replay. They also show that retrospective memory evolution is not unique to PFKE. A complementary issue is how a newly validated predictive relationship can actively identify relevant historical observations, reinterpret earlier outcomes, and generate independently testable rules or learning materials. Furthermore, maintaining linguistic insights in memory does not by itself ensure that a lightweight task model can subsequently apply them without consulting an LLM.

Embodied lifelong agents offer particularly relevant comparisons. Voyager uses an automatic curriculum, a growing library of executable skills, and feedback-guided program improvement to explore and acquire skills in Minecraft \cite{wang2024voyager}. Lifelong Robot Library Learning extends this direction to robotic manipulation through self-directed exploration, experience retrieval, and the abstraction of reusable skills \cite{tziafas2024lrll}. Such systems show that LLM reasoning can support open-ended skill acquisition and composition rather than only solve fixed tasks. In comparison, PFKE focuses on the continuous development of descriptive and predictive knowledge about the environment, including how a relation's applicability changes across objects and contexts. Knowledge propagated to a related object is treated as a hypothesis when its applicability is uncertain. Counterexamples can trigger the discovery of additional features or a modification of the relationship; once independently validated, the evolved knowledge becomes a source for subsequent propagation. This recursive process connects analogical reuse to further knowledge development rather than assuming that source knowledge will transfer unchanged.

Knowledge distillation provides a further complementary technique for transferring information from a larger teacher to a smaller student model \cite{hinton2015distill}. PFKE likewise seeks to convert accumulated knowledge into efficient task-specific capabilities, but distinguishes explicit knowledge application, hypothesis generation, and the construction of learning features and materials. The teacher information is derived from evolving, evidence-supported relationships rather than only a fixed teacher's output distribution. The same knowledge can consequently support historical reinterpretation, learning about related objects, and adaptation to later tasks. Transfer remains conditional on relevance and evidence; reliable zero-shot performance cannot be assumed for every future task. Similarly, retaining provisional hypotheses and continuing interaction before their validation is complete is distinct from proving reliable action selection when physical outcomes remain unavailable for long periods.

In summary, PFKE builds on continual learning, active perception, symbolic induction, and experiential knowledge reuse. Its intended contribution is their integration into a continuous knowledge-development process in which environmental interaction expands the feature representation, reveals context-dependent limitations, and stimulates recursive refinement and propagation. The resulting knowledge supports both immediate application and incremental small-model learning. The distinction concerns the joint organization of these mechanisms and their behavior in an evolving environment, rather than a claim that the individual techniques of exploration, rule revision, analogy, or memory-based learning are novel. The experimental evaluation focuses on the directly implemented knowledge-development and reuse mechanisms, with broader physical-world capabilities remaining open to further investigation.

\section{Progressive Feature and Knowledge Evolution Model}
\label{sec:model}

The proposed Progressive Feature and Knowledge Evolution (PFKE) model addresses the problem of how an autonomous robot can progressively develop its understanding through interaction rather than assuming that the relevant knowledge is fully specified at initialization. We first characterize the complexity of the external world and then present the framework and its knowledge-development mechanisms.

\subsection{Complexity of the External World and the Necessity of Continuous Understanding}
\label{subsec:pfke_open_world}

The external world of an autonomous robot cannot generally be exhaustively characterized in advance. This limitation arises not only from environmental changes but also from the intrinsic complexity of the world itself. Even in a stable environment, an object can possess numerous properties, functions, and responses that are not apparent in an initial observation. Moreover, relationships among objects and properties can reveal additional regularities that cannot be understood by examining each object independently. Thus, obtaining more observations is not merely a way to improve the estimation of known features; it can also expose previously unrecognized aspects of the world and motivate the construction of new features and knowledge.

Spatial diversity and temporal evolution further extend this difficulty. Different locations may contain distinct entities, environmental characteristics, and functional relationships. With the passage of time, new objects and phenomena may appear, and established relationships may cease to hold. Some properties can be observed only from particular positions, while others become apparent only after an interaction, a delay, or repeated observation. In addition, an apparently general relationship may hold only under particular contextual conditions. Understanding the world therefore involves progressively expanding the spatial and temporal scope of observation, discovering new relationships, and identifying the conditions under which previously acquired knowledge remains valid. Even when a general relationship is correct for many entities, further investigation may reveal special cases that require more specific knowledge.

A central distinction in PFKE is that \emph{competence in a current task does not imply completeness of understanding}. For instance, a robot that identifies an interface from its appearance may still know little about its function, its relation to neighboring devices, or its response to interaction. A task-oriented learning process seeks knowledge sufficient for the current objective, whereas exploratory understanding seeks additional properties, relationships, and applicability conditions, including those whose future utility is not yet known. These two forms of understanding are complementary: task errors reveal concrete limitations of existing knowledge, while exploration can expose new subjects of learning even when the current task is performed successfully. Knowledge obtained in this way may subsequently enable the reinterpretation of past experiences, the understanding of other entities, or the solution of a newly introduced task.

Continuous understanding does not imply that all available knowledge must be studied at all times, or that exhaustive understanding is attainable. Under relatively stable local conditions, the robot may reach a \emph{local knowledge equilibrium}, in which its current knowledge is sufficiently reliable for its activities and intensive investigation of mastered aspects can be reduced. Occasional exploration and subsequent review remain possible. New observations, unexpected relationships, counterexamples, or environmental changes can reopen a previously settled subject. This equilibrium is therefore a reversible allocation of finite learning resources, rather than a terminal state of knowledge development. An unexplored property, a newly encountered relationship, or a question raised by earlier reasoning can become a learning subject without an immediate prediction error. The opportunities exposed by such activities can be retained and revisited as the robot's observation and learning capabilities develop. Continuous understanding therefore does not require continuous execution of expensive LLM reasoning.

\subsection{Overview of the PFKE Framework}
\label{subsec:pfke_overview}

The PFKE framework treats both the features used to describe the world and the knowledge governing their application as products of ongoing interaction. Starting from basic observation, interaction, reasoning, and learning capabilities, the robot develops its understanding along three complementary dimensions: expanding what it observes and recognizes, deepening its understanding of relationships and their applicability, and extending the use of acquired knowledge to past, current, and future activities. These dimensions are connected through continual learning rather than arranged as a one-time sequence of stages.

At interaction step $t$, the robot maintains a state
\begin{equation}
 \mathcal{S}_t=(\mathcal{F}_t,\mathcal{K}_t,\mathcal{H}_t,
 \mathcal{R}_t,\mathcal{M}_t),
 \label{eq:pfke_state}
\end{equation}
where $\mathcal{F}_t$ is the evolving feature space, $\mathcal{K}_t$ is the explicit knowledge archive, $\mathcal{H}_t$ is the experience archive, $\mathcal{R}_t$ describes discovered applicability regions, and $\mathcal{M}_t$ contains task-specific and, where appropriate, auxiliary predictive models. A large language model (LLM) reasons over accessible observations and previous knowledge to propose hypotheses and observation plans. Bounded symbolic search complements the LLM by editing existing relations, identifying local exceptions, and screening candidate knowledge using actual experiences. Small models support routine prediction and learn from both measured outcomes and reliable knowledge. The mechanisms form a feedback loop: interaction produces experience; experience supports discovery and validation; validated discoveries promote further knowledge development and learning; and the resulting models and knowledge support subsequent interaction.

An experience is represented by $e_i=(t_i,d_i,l_i,o_i,\hat y_i,y_i)$, where $d_i$ is the task, $l_i$ is the location or object context, $o_i$ contains the observations actually acquired, $\hat y_i$ is the original prediction when available, and $y_i$ is the observed outcome when available. Observation provenance and availability are retained. An unknown outcome is not treated as a negative or successful outcome. PFKE separates ordinary learning experiences from independent knowledge-admission and subsequent deployment-review observations; evaluation samples are not used for discovery, validation, or learning. This separation is particularly important because a hypothesis generated from a small number of experiences can appear accurate without describing a reproducible relationship.

\subsection{Progressive Feature Discovery and Knowledge Evolution}
\label{subsec:pfke_feature_discovery}

\textit{Evolving features and relations.} A feature can describe an intrinsic property, a spatial relationship, a delayed response, or a composition of previously observed properties. Let
\begin{equation}
 f=(d_f,g_f,V_f), \qquad g_f(o)\in\{0,1,\bot\},
 \label{eq:pfke_feature}
\end{equation}
where $d_f$ denotes its meaning, $g_f$ is an executable feature expression, $V_f$ is the set of observation views needed to evaluate it, and $\bot$ indicates insufficient information. The Boolean representation is used in our implementation; the conceptual framework is not restricted to binary features. A generic vocabulary of sensing operations and expression operators is available initially, but the task-relevant properties, concrete signal identities, and their combinations are not enumerated in advance. A proposed semantic description must therefore be grounded in obtainable evidence before it becomes useful for prediction. Initially, a readily obtainable feature may be sufficient for a particular task. This feature can be learned and used without waiting for a complete description of the entity. Subsequent interaction may reveal a more informative feature, require a combination with the original feature, or identify a context in which the original feature is inadequate. The new feature can then supplement or replace the original one for that task while the original knowledge remains available for other contexts. Thus, the robot does not need to know all relevant features before it begins learning and application.

We represent an explicit knowledge hypothesis as
\begin{equation}
 k=(d,l,s,g_k,p_k,z_k,\sigma_k,\mathcal{E}_k),
 \label{eq:pfke_knowledge}
\end{equation}
where $d$ and $l$ denote the task and context, $s$ is an applicability condition, $g_k$ is a feature expression, $p_k$ is its predictive polarity, $z_k$ identifies the predicted task outcome or observable response, $\sigma_k$ describes its validation status, and $\mathcal{E}_k$ records its supporting and contradictory evidence. For a binary relation, its prediction is $q_k(o)=g_k(o)$ if $p_k=1$, and $q_k(o)=1-g_k(o)$ otherwise, provided that the scope condition is satisfied and all necessary observations are available. A feature expression and the knowledge that interprets it are distinct: a feature can remain informative even when an associated predictive relation is not reliable enough for direct application.

\textit{Evolution of knowledge.} PFKE develops knowledge not only by generating unrelated new hypotheses, but also by modifying previously acquired relations. Let $\mathcal{A}_t$ be the set of grounded elementary predicates extracted from the robot's acquired observations. A candidate set can be expressed as
\begin{equation}
 \mathcal{C}_t=\mathcal{C}^{\mathrm{LLM}}_t\cup
 \bigcup_{k\in\mathcal{P}_t}\operatorname{Edit}(g_k,\mathcal{A}_t),
 \label{eq:pfke_evolution}
\end{equation}
where $\mathcal{P}_t$ contains selected existing or failed hypotheses. The editing operations include adding, replacing, or removing predicates, modifying logical operators, and forming new compositions. For example, if $g_1=a\oplus b$ is inadequate in a new context, a candidate $g_2=(a\oplus b)\oplus c$ may be investigated when $c$ has actually been observed. Other candidates may simplify the original expression or replace its operator. Neither a particular edit nor a particular operator is presumed correct.

Candidate expressions are screened on ordinary training experiences, preferably from the relevant recent context. The screening considers completeness of observations, predictive gain, agreement across temporally separated training subsets, and correction of previous errors. Equivalent expressions within the same context are avoided where possible. A further optional screening criterion compares a candidate with an already reliable relation and retains potentially valuable alternatives when they improve prediction, reduce observation cost, or fill an observation gap. These are resource-allocation heuristics, not guarantees of knowledge quality. In particular, excessively restrictive comparison may prevent useful discoveries. The resulting candidate remains pending until independent evidence supports its application.

For a labeled evidence set $D$ containing both classes, define the balanced accuracy of a binary relation as
\begin{equation}
 \operatorname{BA}(k;D)=\frac{1}{2}\sum_{b=0}^{1}
 \frac{\sum_{i\in D}\mathbb{I}[y_i=b,\,q_k(o_i)=b]}
 {\sum_{i\in D}\mathbb{I}[y_i=b]},
 \label{eq:pfke_ba}
\end{equation}
where only observations sufficient for evaluating the relation are included. A minimum sample count and support for both classes are required. The ordinary admission procedure evaluates pending hypotheses on new validation observations collected after their proposal; a prediction target may also be an actually observed response instead of the current task label. An established relation can be revised or suspended when subsequent evidence contradicts it. The archive preserves rejected and superseded hypotheses as possible subjects for future investigation without treating them as currently reliable knowledge.

At the feature-space level, the continuing process can be summarized by
\begin{equation}
 \mathcal{F}_{t+1}=\operatorname{Revise}
 (\mathcal{F}_t\cup\Delta\mathcal{F}_t,\mathcal{E}_{t+1}),
 \label{eq:pfke_feature_evolution}
\end{equation}
where $\Delta\mathcal{F}_t$ contains newly grounded feature hypotheses and $\mathcal{E}_{t+1}$ denotes newly available evidence. Revision here describes the conceptual development of feature knowledge: a candidate can be validated, combined, restricted in applicability, or demoted. It does not imply that the input dimensions of a trained neural network must be physically deleted whenever a feature becomes less useful. The original records and previous hypotheses are retained so that an apparently superseded feature can be reconsidered under new conditions.

\subsection{Spatiotemporal Extension for Active Knowledge Discovery}
\label{subsec:pfke_spatiotemporal}

Progressive knowledge development depends on the scope of the robot's experience. The robot cannot necessarily determine a relevant feature from its current view, nor can it assume that its current surroundings expose all phenomena worth investigating. It may need to observe neighboring entities, change its viewing position, examine a rear surface, or wait for a delayed response. Let $o_t^0$ be the initial observation, $A_t$ the set of additional observation operations, and $c(a)$ the cost of operation $a$. The resulting observation and resource constraint are
\begin{equation}
 o_t=o_t^0\cup\bigcup_{a\in A_t}o_t^a,
 \qquad \sum_{a\in A_t}c(a)\leq B_t.
 \label{eq:pfke_observation}
\end{equation}
The robot chooses additional observations using the requirements of established and pending relations, LLM-generated plans, and opportunities for exploration. For a poorly understood context, it can also investigate affordable combinations of views that have seldom been acquired together. This is important because observing two properties separately may not reveal their joint relationship to the outcome. Such exploration is conducted under a common observation budget and competes with other evidence-acquisition activities; collecting more views is not necessarily beneficial when a simpler relation already suffices.

For example, a robot may initially associate the visual appearance of a USB interface with data transmission. After encountering similar charging interfaces, it can investigate nearby power outlets, functional markings, or observable device responses. The spatial relationship to a power outlet is a hypothesis about function, not a universal definition. Further observations may reveal that the same contextual feature is informative only under particular conditions. Thus, discovering a new property can lead both to a new predictor and to a deeper understanding of the applicability of existing predictors.

Spatial extension serves two related purposes. The robot can acquire additional evidence about its present object by changing the observation position or inspecting neighboring objects. It can also extend its activities to different environments to discover new aspects of apparently familiar entities. For example, interfaces in a classroom, a computer laboratory, and an industrial environment may exhibit different functional and contextual relationships. Knowledge learned in one location is a hypothesis for investigation in another, not a universally valid rule. Temporal extension likewise includes both waiting for a particular delayed response and observing changes across repeated visits or a longer historical interval. The latter can reveal phenomena that the robot did not previously know to investigate.

These two forms of extension are complementary. A known evidence requirement can motivate deliberate movement or waiting, whereas broader activity across locations and time can expose phenomena for which the robot has not yet formulated a feature or hypothesis. A joint spatiotemporal investigation may also be necessary: for example, a response to interaction may be observable only from a particular location after a delay. The resulting evidence can support the discovery of a relationship between properties that would remain unrecognized when each view is acquired separately.

When the robot has a candidate explanation, observations can be selected to distinguish competing hypotheses, seek counterexamples, or obtain evidence about their applicability. When no adequate hypothesis exists, broader or opportunistic exploration can expose information from which new hypotheses can be formed. The outcome of each exploration becomes new experience and can initiate another round of reasoning. Observation requirements and successful acquisition procedures can be retained for reuse in the framework. In this way, increasing the scope of experience can improve both what the robot understands and how it obtains evidence. Learning an entirely new physical sensing or interaction skill is a broader extension of this principle; the present implementation instead selects and combines available observation operations.

\subsection{Progressive Knowledge Refinement and Dynamic Organization}
\label{subsec:pfke_refinement}

\textit{Discovery of applicability conditions.} Acquiring more relations does not necessarily improve understanding if the robot cannot determine where each relation is useful. Suppose an established relation $k_1$ applies to entities A, B, and C. Further experience may reveal that a new relation $k_2$ is more accurate for B but is unsuitable for A and C. A global comparison of the two relations can reject $k_2$ despite its local value, while replacing $k_1$ globally can destroy previously correct predictions. PFKE therefore treats the applicability condition itself as knowledge to be discovered, validated, and refined.

An applicability region is specified by a base context and a sequence of observed conditions. Let $s_r(o)$ denote the condition for region $r$. A proposed gate $h(o)$ partitions that region into two child regions,
\begin{equation}
 \begin{aligned}
 s_{r^+}(o)&=s_r(o)\land h(o),\\
 s_{r^-}(o)&=s_r(o)\land\neg h(o).
 \end{aligned}
 \label{eq:pfke_partition}
\end{equation}
In the structured-observation implementation, a base context may use visible family and interaction-mode markers, while candidate gates are generated from actually observed local attributes, such as texture or shape. These markers do not specify the correct predictive relation, and the finer applicability conditions are not supplied to the robot. Missing information does not establish either branch of a gate.

The robot selects a reference relation $k_r$ in a region using available recent training evidence. It searches for observed conditions under which the reference relation performs worse than elsewhere in the same region. For a gate $h$, let $D_h^+$ and $D_h^-$ be the training observations in its two branches with sufficient reference evidence. A useful candidate gate exhibits an error concentration, for example
\begin{equation}
 \operatorname{BA}(k_r;D_h^-)-
 \operatorname{BA}(k_r;D_h^+)\geq\delta_s,
 \label{eq:pfke_scope_contrast}
\end{equation}
with adequate support in both subsets. The robot then develops a candidate relation $k'$ for the positive branch from its observed predicates. It can edit the reference expression or form a new composition that does not contain it. Candidate gates and predictors are screened together using training observations. This distinguishes knowledge refinement from a predefined hierarchy of object categories.

\textit{Independent local validation.} A promising gate and local relation must be checked using new deployment observations collected after the proposal. Let $D_{r^+}^{\mathrm{new}}$ contain observations satisfying the proposed condition and sufficient to evaluate both the reference and candidate relations. The local admission criteria are
\begin{equation}
 \begin{aligned}
 \operatorname{BA}(k';D_{r^+}^{\mathrm{new}})&\geq\tau_r,\\
 \operatorname{BA}(k';D_{r^+}^{\mathrm{new}})
 -\operatorname{BA}(k_r;D_{r^+}^{\mathrm{new}})&\geq\delta_r,\\
 \sum_{i\in D_{r^+}^{\mathrm{new}}}
 \bigl(\mathbb{I}[q_{k'}(o_i)=y_i]
 -\mathbb{I}[q_{k_r}(o_i)=y_i]\bigr)&\geq m_r.
 \end{aligned}
 \label{eq:pfke_local_admission}
\end{equation}
The criteria use common complete observations, require a minimum sample count and support for both classes, and evaluate the candidate with its previously selected polarity. The reference relation's accuracy outside the proposed condition is recorded, but poor performance there does not invalidate a demonstrably useful local relation. The other branch is evaluated and maintained independently. A candidate that cannot obtain sufficient independent evidence within its allocated study period does not become an active rule.

\textit{Dynamic organization of regional knowledge.} A validated partition describes the discovered structure of applicability, not an immutable association between a region and the relation that originally motivated it. For each leaf region $r$, PFKE maintains a candidate pool $\mathcal{K}(r)$ and an active relation $k_r^*$, which may change over time. The pool includes relevant previously validated base relations and applicable refined relations inherited along the region's path. A rule that was unreliable over a broader scope can become useful in a narrower scope only after obtaining adequate new local evidence.

Each candidate is evaluated on successive independent local observation windows. A sufficiently reliable candidate becomes eligible for application in that region. If the incumbent remains eligible, a challenger replaces it only when a comparison on common complete evidence demonstrates the required gain and net improvement in correct predictions. If the incumbent becomes unreliable, it loses its application eligibility and another independently supported local rule can take its place. If no rule is eligible, the region uses the small model rather than an obsolete parent-rule snapshot. The same explicit expression may consequently be active in one region but inactive in another. A discovered partition is retained even if a particular regional relation is suspended.

Refinement can be applied recursively to either child region. For example, the robot may first learn a general relation $g_1=X$, then discover a condition $h_1$ under which $g_2=Y$ is more appropriate, and later discover a condition $h_2$ within that special region requiring $g_3=Y\oplus Z$. The resulting knowledge application can be illustrated by
\begin{equation}
 q(o)=\begin{cases}
 X, & h_1(o)=0,\\
 Y, & h_1(o)=1,\ h_2(o)=0,\\
 Y\oplus Z, & h_1(o)=1,\ h_2(o)=1.
 \end{cases}
 \label{eq:pfke_refine_example}
\end{equation}
The expressions in this example are illustrative of the evolving structure, not a prescribed target rule. Each regional predictor is independently maintainable. Local errors and recent evidence guide further refinement so that errors in a small exceptional group are not necessarily hidden by high overall accuracy. This implementation uses a bounded-depth binary partition and does not claim to induce arbitrary conceptual hierarchies or merge regions automatically. Its purpose is to support increasing local precision while retaining useful knowledge in other regions.

\subsection{Retrospective and Recursive Knowledge Propagation}
\label{subsec:pfke_propagation}

Newly acquired knowledge can change the significance of experiences beyond those from which it was obtained. PFKE uses a validated discovery not only as an additional predictor but also as a trigger for further investigation of historical observations and other entities.

\textit{Retrospective reinterpretation.} An earlier experience may have been incorrectly interpreted because the robot lacked a relevant feature or relation. When a new relation $k$ becomes available, the robot retrieves relevant historical experiences according to its task and observed context or indexed family. A potential historical inconsistency is identified when
\begin{equation}
 \mathcal{J}(k)=\{e_i\in\mathcal{H}_t:\ s_k(o_i)=1,\
 q_k(o_i)\ne\bot,\ q_k(o_i)\ne\hat y_i\}.
 \label{eq:pfke_retro}
\end{equation}
Here $s_k$ denotes the applicable scope, and a usable original prediction is required. The newly identified inconsistency is a reason for review, not proof that the earlier decision was wrong. If the original outcome is recorded, the robot compares both predictions with that outcome. Otherwise, the robot may attempt to recover the missing outcome or collect further evidence when feasible. Only independently available or confirmed outcomes support a recorded correction; unresolved cases remain archived. Relevant confirmed experiences can then receive greater replay priority.

Knowledge-triggered retrieval differs from periodic replay because the newly acquired relation determines which historical observations and predictions deserve renewed attention. An index of observable contextual attributes can reduce the need to repeatedly scan unrelated records. Retrospective observations can also provide counterexamples that motivate further feature discovery or refinement, provided the required information actually exists in the archive. The original experience and its revisable interpretation remain distinct.

The historical value of a discovery is not restricted to finding earlier incorrect predictions. Previously correct but poorly understood experiences can also reveal the distribution of a new property, relationships among objects, or the limitations of a newly proposed explanation. For example, discovering a relationship between charging interfaces and their surroundings may motivate renewed examination of older interface observations, including interfaces that were correctly identified but whose contextual relationships were not investigated. The new knowledge may reveal a pattern across those experiences or expose counterexamples. A newly discovered feature can change which observations are considered relevant, what information is extracted from them, and how seemingly unrelated experiences are connected. If the necessary observation was never acquired, it remains an unresolved lead rather than fabricated evidence. Revisiting the object is an option when the environment permits it. The retrospective verification focuses on confirmed recoverable errors; it does not establish the ability to recover every missing historical observation.

\textit{Analogical propagation and recursive evolution.} A relation discovered for one object may describe functional roles that are also present in another object, even when the two objects differ in appearance or in the locations of their relevant signals. Let $k_i$ be an established relation involving observed roles $\rho_1,\ldots,\rho_m$. Given an observed correspondence $\phi_{ij}$ between the source roles and target-object observations, PFKE constructs a candidate
\begin{equation}
 k_{i\rightarrow j}=\operatorname{Map}(k_i,\phi_{ij}).
 \label{eq:pfke_analog}
\end{equation}
The mapping preserves the relational structure but replaces the source's observation references with the target's acquired references. In our implementation, these correspondences are constructed from observed functional-role metadata; the correct logical operator and target-specific required views are not given by the correspondence. Propagation is scheduled for targets for which the relevant roles have actually been observed. The mapped relation is pending and must be independently validated on the target before direct use.

A failure of the mapped relation is itself valuable evidence. Some targets share the source relation, some require a changed operator, and others require an additional contextual feature. The robot analyzes correct and incorrect predictions and applies the knowledge editing mechanism to relevant failed relations, using observations acquired from the target. For example, an established two-role relation may evolve into a three-role relation after a context indicator is observed. The revised hypothesis must again pass independent target validation. Once accepted and available for use, the newly developed relation can become a source for further propagation. The resulting process is recursive:
\begin{equation}
 k_i\xrightarrow{\mathrm{map}}k_{i\rightarrow j}
 \xrightarrow{\mathrm{edit}}k_j'
 \xrightarrow{\mathrm{map}}k_{j\rightarrow u}.
 \label{eq:pfke_recursive}
\end{equation}
Each application or edit is subject to evidence and validation in its respective context; propagation does not establish universal validity. Propagation can also inform related tasks and their observation procedures: a contextual feature learned for one task may suggest a new observation for another task, and a previously learned acquisition procedure may help obtain the corresponding evidence. In the broader framework, a candidate is propagated as a hypothesis and reliable knowledge is reused only within an appropriate validated scope. The specific mechanism verified for cross-object propagation uses observable role correspondences. This feedback between reuse and development enables knowledge acquired during one transfer to support subsequent transfers. The retrospective and analogical experiments instantiate these mechanisms with family-indexed historical review and role-based Boolean relations, respectively, rather than requiring unrestricted semantic analogy or an identical observation policy in every task.

\subsection{Knowledge-Assisted Small-Model Learning}
\label{subsec:pfke_learning}

\textit{Separation of knowledge roles.} A knowledge item has different value for direct prediction, further investigation, and neural learning. PFKE therefore distinguishes (i) application knowledge, which is currently reliable in the relevant context; (ii) investigative knowledge, including established relations, unresolved candidates, and relevant failed hypotheses used to motivate further observation and revision; and (iii) learning knowledge, whose verified features provide inputs or training information to the small model. These categories need not be disjoint. In particular, a validated non-active alternative can still supply a useful input feature or evidence-acquisition clue. Suspended relations are not automatically usable as reliable training labels. A rule used to generate training targets must satisfy more stringent applicability and reliability requirements than a feature used merely as an input. In particular, learning importance and application importance need not coincide: a well-mastered feature can remain important for routine application while requiring little further study, whereas an uncertain newly discovered relation can have high investigative priority before it is eligible for direct prediction. Learning resources can consequently shift to unexplored or inadequately understood properties instead of repeatedly studying the most frequently used features.

\textit{Incremental representation and model growth.} Let $\mathbf{b}(o)$ be a basic encoding of the acquired observation and $\mathcal{L}_{d,t}$ the feature expressions selected for learning by task $d$. The small model receives
\begin{equation}
 \mathbf{x}_{d,t}(o)=\left[\mathbf{b}(o),\
 \{(v_f(o),m_f(o))\}_{f\in\mathcal{L}_{d,t}}\right],
 \label{eq:pfke_input}
\end{equation}
where $m_f(o)=\mathbb{I}[g_f(o)\ne\bot]$ indicates availability, and $v_f(o)=g_f(o)$ when available and zero otherwise. For a context-dependent feature, its scope condition can be incorporated into the executable expression. The availability component prevents the model from treating an unobserved feature as a measured negative. A task-specific neural predictor produces $p_{d,t}=M_{\theta_{d,t}}(\mathbf{x}_{d,t}(o))$. In the implemented MLP, adding new features expands the input layer and semantic shortcut with zero-initialized new weights while preserving existing parameters and optimizer states. The representation can thus grow without an immediate change in the previous predictor solely due to dimensional expansion; subsequent learning can still alter its performance. More generally, different tasks may require different feature subsets and different small models. Newly discovered features can motivate the training of an additional extractor or model rather than the immediate replacement of a useful existing predictor. The verified implementation focuses on incremental expansion and retraining of task-specific models, not autonomous synthesis of arbitrary neural architectures.

\textit{Learning materials from knowledge.} PFKE uses actual labeled experiences and knowledge-derived materials to train the small model. When a reliable relation becomes available, relevant previous or new training observations are selected if the rule is applicable, evaluable, and consistent with their measured outcomes. Additional training variants can be formed by removing or changing irrelevant observations, or by recombining measured views from the same scope. The rule's applicability and required observations are checked again. The inferred label of a recombined observation is a weak label, not an independently measured outcome. Such materials remain distinct from knowledge-validation and test samples.

Let $D_t$ denote selected real training experiences and $W_t$ denote selected knowledge-derived materials. The training objective can be written as
\begin{equation}
 \min_{\theta}\sum_{(o,y)\in D_t\cup W_t}
 \omega(o,y)\,\ell\bigl(M_\theta(\mathbf{x}(o)),y\bigr),
 \label{eq:pfke_learning}
\end{equation}
where $\ell$ is the task loss and $\omega$ represents normalized sampling or learning weights. In the implementation, training uses weighted replay and binary cross-entropy under a bounded gradient-update budget. Recently incorrect predictions, unresolved contexts, and confirmed historical errors can receive increased attention. Derived materials are class-balanced and partly selected according to the small model's residual relative to the weak label; this residual indicates a learning opportunity, not necessarily an independently verified error. Once a base scope has been partitioned, its reliable regional rules, rather than an unrestricted general rule, provide the corresponding symbolic weak labels. This prevents inappropriate generalization of local exceptions during learning.

\textit{Reversible mastery and internalization.} Mastery is assessed by neural-only performance on independent deployment observations, rather than by the hybrid predictor. For ordinary feature knowledge, sufficiently accurate consecutive windows reduce routine explicit assistance and learning priority. A reliable rule can be recalled when neural predictions are uncertain or disagree with it; later degradation of neural-only performance can reopen learning. Regional knowledge application is separately governed by local rule eligibility. Thus, knowledge validation, knowledge application, and neural internalization are distinct processes. Improvements in hybrid accuracy do not by themselves establish that the small model has mastered the same relation.

\subsection{Multi-feature Cross-verification and Application}
\label{subsec:pfke_confirmation}

A robot does not need to collect all known features in every interaction. It can initially use readily available evidence and subsequently acquire further evidence when its judgment is uncertain, when different features disagree, or when a current decision merits stronger confirmation. For instance, a tentative judgment that an interface is charging-only based on nearby power outlets may be checked against a functional marking or a separately obtained diagnostic response. Similarly, a visual judgment that a path is traversable may be supplemented by distance measurements and observations from another position. The additional feature may confirm the earlier judgment, expose an exception, or distinguish between alternative explanations. The role of a feature can change over time: a property used initially for recognition may later serve as complementary evidence, while a newly learned feature becomes the primary predictor in a particular context.

Additional features can play different roles: an alternative predictor can provide a fallback when primary evidence is unavailable; a complementary feature can discriminate between explanations that agree on the initial evidence; and jointly observed features can define a new predictive relationship. Their agreement is useful only to the extent that the observations are reliable and the relations applicable; agreement between dependent features does not itself establish independent confirmation. The choice of further observation can consider the remaining ambiguity, contextual reliability, and acquisition cost. The bounded acquisition in Section~\ref{subsec:pfke_spatiotemporal} and the agreement-based application described below instantiate this principle; they do not assume independence of features or guarantee that acquiring an additional feature improves accuracy. Repeated disagreement can also become a subject of further investigation rather than merely a reason to select one feature over another. In physical deployment, the consequences of an incorrect action and external safety constraints should additionally influence whether to seek more evidence or defer the action. Such risk-sensitive physical action selection is a design consideration beyond the structured-observation verification reported here.

\textit{Context-dependent application.} For a partitioned context, PFKE identifies the unique compatible leaf region and uses its eligible active relation if the required observations are available. If routing is ambiguous or no reliable local rule applies, the small model is used alone. For unpartitioned contexts, active validated relations support prediction when their required observations are present and their votes agree; a separately validated complementary relation may fill an observation gap. A typical binary prediction is
\begin{equation}
 \hat p=\begin{cases}
 (1-\alpha)p_{d,t}+\alpha q^*(o), &\text{usable knowledge},\\
 p_{d,t}, &\text{otherwise},
 \end{cases}
 \label{eq:pfke_fusion}
\end{equation}
where $q^*(o)$ denotes the selected regional or agreeing explicit prediction and $\alpha$ is the fusion weight. Explicit knowledge can be useful before the small model has fully internalized it. Conversely, the neural predictor is available when knowledge is incomplete or inconsistent. A persistent disagreement between individually useful relations may indicate a missing applicability condition or an undiscovered feature. Such experiences are returned to the investigation process rather than being resolved by assuming that the majority of relations must be correct. The verification evaluates the implemented acquisition, rule selection, and prediction mechanisms; it does not separately establish optimal sequential confirmation or physical safety performance.

\subsection{Provisional Learning and Delayed Knowledge Refinement}
\label{subsec:pfke_provisional}

The consequences of an interaction may become available only after a delay or may remain unobservable. Waiting for every final outcome before retaining any experience would unnecessarily restrict continued activity. PFKE distinguishes measured intermediate observations, provisional interpretations, and verified knowledge. The robot can learn an observable property or a relationship between measured quantities even when the final task outcome is not available. The absence of a recorded negative consequence, however, is not evidence of a successful action. Unlike the deliberate acquisition of a delayed observation in Section~\ref{subsec:pfke_spatiotemporal}, here the time or availability of the final outcome may not be under the robot's control. Unresolved hypotheses retain their assumptions, supporting observations, and missing evidence; they do not become verified predictors or authoritative training labels solely because no contradiction has yet been observed.

For example, a robot may face two alternative routes without knowing their eventual traversal times. It can make a provisional choice according to its current objective (such as time or energy efficiency), known constraints, observable obstacles, and earlier experience. After choosing a route, it may observe progress, obstacles, and energy expenditure before knowing whether the destination will be reached or which alternative route is preferable. These intermediate observations can support further investigation without being treated as proof of the final result. Later outcome records, repeated interactions, or new observations may support, restrict, or contradict the provisional interpretation. Associations between delayed outcomes and earlier actions must be established from available contextual and temporal information rather than assumed. 

The robot need not stop all learning or activity while a particular interpretation remains unresolved. It can investigate other aspects of the same entity, retain an unresolved question for later review, or pursue other feasible activities. If an immediate action must be chosen, a provisional interpretation may inform a tentative choice only under independently established safety constraints and acceptable uncertainty; an unobserved adverse outcome is not a safety guarantee. Subsequent reasoning can compare alternative explanations, identify missing evidence, and propose additional investigations. As evidence accumulates, an interpretation may be validated within a specific scope, revised, or rejected. Previously established knowledge may also require renewed validation when its supporting conditions change. 

The implemented pending-hypothesis and independent-admission mechanisms capture the distinction between provisional and validated knowledge; general action planning under missing feedback is a broader framework capability, not a separately established result of the final experiments.

\subsection{Continuous Knowledge Development and Future Task Adaptation}
\label{subsec:pfke_future}

\textit{Continuing allocation of research effort.} An autonomous system should not exhaust its ability to discover new knowledge merely because it has investigated several earlier phenomena. PFKE periodically allocates bounded reasoning and observation resources to unresolved contexts. Recent errors, incomplete knowledge, newly acquired evidence, pending hypotheses, and time since the last investigation influence this allocation. Following the reversible local equilibrium described in Section~\ref{subsec:pfke_open_world}, well-understood contexts can receive less intensive study, while occasional exploration and subsequent review remain available.

In the ordinary feature-evolution mechanism, a rolling allowance controls the number of proposed edits for a task. For a proposal limit $C$ and window length $W$, the remaining allowance can be represented by
\begin{equation}
 b_{d,t}=\max\left(0,C-\sum_{k\in\mathcal{K}^{\rm edit}_d}
 \mathbb{I}[t-W<t_k\leq t]\right),
 \label{eq:pfke_rolling}
\end{equation}
where $t_k$ is the proposal time. Older hypotheses remain archived but no longer occupy the current allowance. Candidate evaluation itself is bounded, and the refinement procedure separately prioritizes leaf regions using recent local errors and waiting time. This permits further investigation throughout a trajectory rather than imposing a permanent lifetime cap. The allocation policy is heuristic: limited evidence, competing hypotheses, and insufficient observation or training resources can still delay or prevent knowledge development.

\textit{Reuse for previously unspecified tasks.} Knowledge can be valuable even if it is not directly required by the current task. During ordinary interactions, the robot can learn relationships between observed properties and responses, as well as the relation between observations and the current task outcome. The observed response itself can provide an auxiliary learning target without knowing which future task will be requested. When a new task $d'$ is introduced, PFKE searches established relations for targets or expressions corresponding to the newly required response. A relation that predicts that response from currently obtainable observations can provide initial knowledge assistance before any labeled experience of the new task.

The reverse direction of a previously learned relationship is not assumed to be valid. If the new task requires predicting a quantity that previously appeared on the input side of a binary relation, the reverse mapping is tested on joint observations collected independently before the task was revealed. Let $D_{\rm pre}$ contain complete historical observations of the two quantities and let $k_{\rm rev}$ denote the candidate reverse predictor. Reuse in this direction requires
\begin{equation}
 |D_{\rm pre}|\geq n_{\rm rev},\qquad
 \operatorname{BA}(k_{\rm rev};D_{\rm pre})\geq\tau_{\rm rev},
 \label{eq:pfke_reverse}
\end{equation}
with both classes sufficiently represented. The empirical association is not interpreted as a causal relation. If no compatible, reliable prior is available, the robot abstains from explicit zero-shot transfer and starts ordinary task learning. A related prior can still seed a pending hypothesis to be tested with new task feedback. For a compatible prior that passes the evidence requirements, its predictive influence can decrease as labeled new-task experience accumulates. Any transferred relation admitted to the new task's own knowledge base must pass subsequent independent validation.

The resulting model connects the expansion of the feature space through spatiotemporal interaction with the refinement of knowledge structure, retrospective and recursive propagation, small-model learning, cross-verification, and the revision of provisional interpretations. The robot continually revises what it knows, where that knowledge applies, and how it can be used. PFKE does not assume that every new task is predictable from earlier experiences, that all exceptions will be discovered within a finite budget, or that every validated relation will be fully internalized. Rather, it provides mechanisms through which accumulated knowledge can support further understanding while allowing revision when the world changes. The following verification evaluates these mechanisms in dynamic open environments, knowledge-refinement scenarios, retrospective and analogical propagation tasks, and future-task adaptation.

\section{Verification}
\label{sec:verification}
We evaluate whether an autonomous agent can progressively acquire and refine knowledge through interaction, propagate acquired knowledge beyond the experiences from which it was learned, and reuse the resulting knowledge for subsequent learning. The experiments address three questions: (i) can the agent continually discover features and refine the scope of existing knowledge without destroying valid prior knowledge; (ii) can newly acquired knowledge enable retrospective reinterpretation and cross-object knowledge evolution; and (iii) can knowledge obtained before a task is specified facilitate its subsequent solution? We use controlled procedural simulations rather than a physical robot, so that changes in the environment, ground-truth relations, and independent evaluation observations are known to the evaluator while remaining hidden from the agent. The experiments assess the proposed knowledge-development mechanisms, not the performance of physical sensing or motion control. The scenarios reflect complementary sources of environmental complexity: changing observable phenomena and locally applicable regularities in Experiment~1, previously unrecognized relations across experiences and objects in Experiment~2, and the initially unspecified relevance of knowledge to future tasks in Experiment~3. They also allow us to examine the supporting observation, application, and delayed-validation processes through recorded interactions, without assuming that all aspects of an open world can be exhaustively learned.

\subsection{Experimental Settings}
\label{subsec:verification_settings}
\textit{Environment and interaction.} The simulated robot encounters objects whose binary functional states must be inferred from available observations. A local observation provides visible attributes (e.g., shape, color, and texture), while additional actions obtain spatially separated or delayed signals. Near and rear views cost one unit each, and a far view costs two; waiting for 4, 32, or 96 simulated time units costs two, three, or four units, respectively. A combined far-and-delayed view costs five units. These views are structured sensor records, not raw images. A functional state can depend on one observed attribute, a distant or delayed signal, or a Boolean combination of signals. Distractor records and changing signal identities prevent an agent from identifying the correct relation by a fixed predefined feature list. The underlying data-generating expressions, future task identity, and evaluation-only object categories are not supplied to the agent. The generic observation primitives and Boolean search operators are, however, predefined. Some environments also expose ordinary family and interaction-mode markers, which support indexing and scope identification but do not specify the correct functional relation. Each interaction begins with a local observation and may acquire additional views under a common cost budget; the costs represent simulated observation effort rather than measured physical time.

\textit{Learning and reasoning configuration.} The predictor is a PyTorch multilayer perceptron (MLP) with hidden widths 256, 128, and 64, GELU activations, and a trainable semantic shortcut. Initially, observations are represented by hashed features. Each admitted explicit feature can extend the input with its Boolean value and an availability indicator, while existing weights and optimizer states are preserved. Missing observations are thus distinguished from negative feature values. The networks are optimized using AdamW and binary cross-entropy. Distinct task heads or object-specific models are used where appropriate, and auxiliary predictors can be learned from observed responses. The LLM is a real remote DeepSeek model (\texttt{deepseek-v4.1-flash-1017}); it receives English descriptions of acquired observations, outcomes, and applicable previous knowledge and proposes executable feature expressions or evidence-acquisition plans. In the proposed method, bounded symbolic editing, scope discovery, independent validation, knowledge management, and neural learning complement the LLM; they are not all performed by the LLM itself. Table~\ref{tab:ver_setup} summarizes the common configuration. The retrospective experiment deliberately uses verified source relations from a controlled source experiment rather than LLM calls to isolate historical search and reinterpretation.

\textit{Evidence separation and fairness.} Online predictions are made before feedback is received. In the discovery and refinement scenes, additional study observations can be used for learning; validation and deployment/calibration observations are held out from ordinary training and candidate-generation prompts. A newly refined relation must demonstrate a local improvement on complete common deployment observations collected after its proposal. The default admission criterion is balanced accuracy (BA) of at least the configured reliability threshold, a minimum gain over the reference relation, and adequate support for both outcome classes. Subsequent independent reviews may replace or suspend a local rule, with neural prediction available when no reliable rule applies. Test observations are independently generated and are not used to select, validate, or train a rule. The same exogenous environment seeds and per-instance observation budget are used across methods; study, validation, and test schedules are matched within each scenario, while the selected observations may differ. Actual LLM calls, input/output token usage, model capacity, and symbolic-search costs may vary. Thus the comparisons are resource-controlled, but not exact compute-matched comparisons.

\begin{table}[t]
\centering
\caption{Common experimental settings. Additional action costs depend on the simulated observation type.}
\label{tab:ver_setup}
\footnotesize
\setlength{\tabcolsep}{3.2pt}
\begin{tabular}{@{}lc@{}}
\toprule
Setting & Value \\
\midrule
Interaction steps per trajectory & 320 \\
Independent environment seeds & 3 \\
Completed trajectories (including ablations) & 72 \\
Test interval / samples per target & 20 / 64 \\
Observation budget & 7 \\
Hashed input dimensions & 256 \\
Training interval / gradient steps & 4 / 8 \\
Mini-batch / replay limit & 32 / 384 \\
Learning rate & 0.001 \\
LLM reflection interval / call cap & 8 / 40 \\
LLM temperature & 0.2 \\
Study probes / interval (Exp.~1) & 2 / 2 \\
Validation and deployment probes each / interval & 4 / 2 \\
Minimum complete validation samples & 12 \\
Mastery / BA admission threshold & 80\% \\
Local BA gain for admission & 8 pp \\
Archive size (retrospection) & 2000 \\
\bottomrule
\end{tabular}
\end{table}

\textit{Evaluation metrics.} Online accuracy is the fraction of correct pre-feedback predictions. Average test accuracy (Avg.) is the accuracy over all ordinary test observations in the device and future-task scenes; in the propagation scenes, it is the mean of the periodic test accuracies. Final accuracy (Final) is measured at the last checkpoint. Neural-only accuracy (NN) uses the trained predictor on the observations already acquired, without explicit knowledge fusion; it is not an independent acquisition policy. BA is the arithmetic mean of the two class recalls and is used to judge a knowledge relation on independent evidence. In the open environment, knowledge coverage is the fraction of active phenomena whose final test accuracy reaches the mastery threshold in Table~\ref{tab:ver_setup}. In the refinement scene, subgroup accuracies are reported instead, because all subgroups share a base family. Historical-error recall is the fraction of evaluator-defined recoverable errors actually identified and confirmed. Search operations count index-building reads, metadata inspections, and historical rule evaluations. For analogical propagation, we report final accuracy on similar, counterexample, and conditional objects, accepted relations, and recursive discoveries (accepted relations at propagation/evolution depth at least two). For the future-task scene, zero-shot accuracy precedes any labeled training on the newly revealed task; early accuracy uses its first 20 online predictions. The accuracy after ordinary task training is also reported. Computational indicators include the number of reflection calls, reported tokens, training updates, and simulated observation cost.

For a complementary process-level analysis of Experiment~1, we record whether an acquired observation includes both spatial and temporal information (including a single far-and-delayed observation), separately for ordinary online and additional study interactions. We also measure the fraction of study time indices at which the ordinary online prediction was correct, to determine whether study continues even without an immediate failure. To characterize knowledge application on the same test observations, we count predictions corrected by explicit knowledge relative to the neural-only prediction, and predictions made incorrect by that application. These paired changes measure the realized effect of the implemented hybrid predictor, not the accuracy of an independent confirmation policy. Proposal-to-admission latency is measured in activity steps and is distinct from the simulated waiting cost of a sensor observation.

All reported aggregate values are equal-weight means across independent seeds; where shown, the dispersion is the sample standard deviation (SD). Subgroup accuracy is first computed within each seed and then averaged, not weighted by the number of samples across seeds. The learning curves show the mean test accuracy at each checkpoint with one-SD bands clipped to the feasible range. These are descriptive results, not confidence intervals or significance tests.

\subsection{Progressive Feature Discovery and Knowledge Refinement}
\label{subsec:verification_evolution}
\textit{Evolving knowledge structure.} This experiment tests the hypothesis that a newly discovered relation should improve the part of the world to which it applies without replacing useful general knowledge elsewhere. The robot encounters devices belonging to the same visible family and interaction mode. At first, a single signal $X$ correctly predicts the functional state of every device. Later, devices with a particular texture require a different signal $Y$. Subsequently, a subset of those devices, distinguishable by a shape attribute, requires a combination of $Y$ and a third signal $Z$. For the evaluator, let $g$ indicate the texture condition and $h$ the nested shape condition. The final functional relation is
\begin{equation}
 y=\begin{cases}
 X, & g=0,\\
 Y, & g=1,\ h=0,\\
 Y\oplus Z, & g=1,\ h=1,
 \end{cases}
 \label{eq:ver_refinement_world}
\end{equation}
where $\oplus$ denotes exclusive OR. In the first phase, all devices follow $X$; in the second phase, $Y$ applies to the whole exceptional group; only in the third phase does the nested exception appear. The two environmental changes occur at step indices 106 and 213. The evaluator designates the unaffected, exceptional, and nested exceptional groups as A/C, B$_1$, and B$_2$, respectively. Signal identities, spatial/temporal view assignments, and gate attribute values vary by seed. Neither the three group labels nor change times are exposed to the learning system. Color is independently randomized in this scene to avoid a simple shortcut. The agent must discover the relevant observable condition from its own correct and incorrect predictions, develop a local relation, collect independent evidence, and retain or reselect a reliable relation outside the exceptional region. The task is therefore more than identifying additional features: it requires learning when a relation should be used.

We compare PFKE with three alternatives. \emph{LLM-Managed} (LLMReactiveManaged) uses the same LLM interface and ordinary validated-knowledge management, but lacks PFKE's explicit knowledge editing and hierarchical refinement. \emph{NoRefinement} disables hierarchical scope splitting and its associated acquisition, routing and learning interfaces, retaining other PFKE mechanisms including ordinary evolution and competition. \emph{Flat} (NoRefinement+NoCompetition) further disables competition and uses the original flat collection of validated rules with agreement-based application and neural fallback. It is a concrete flat alternative, not a theoretical upper bound on flat ensembles. All can discover complex Boolean expressions through their permitted mechanisms; none is prohibited from proposing the correct functional relation. The role-separation ablation is discussed below.

\begin{table*}[!t]
\centering
\caption{Knowledge refinement: average, final and final neural-only (NN) test accuracy (mean $\pm$ SD, \%); final subgroup accuracy (mean, \%). NoRoleSep. is the role-separation ablation. For PFKE, pooled correct/total counts are 111/111 (A/C), 42/42 (B$_1$), and 35/39 (B$_2$).}
\label{tab:ver_refinement}
\footnotesize
\setlength{\tabcolsep}{3.2pt}
\begin{tabular}{@{}lcccccc@{}}
\toprule
Method & Avg. & Final & NN & A/C & B$_1$ & B$_2$ \\
\midrule
LLM-Managed & $74.32\pm3.62$ & $66.67\pm21.33$ & $60.94\pm16.46$ & 79.72 & 45.63 & 52.70 \\
NoRefinement & $79.79\pm1.13$ & $81.77\pm2.39$ & $80.21\pm0.90$ & 86.95 & 77.18 & 67.94 \\
Flat & $78.94\pm3.29$ & $79.17\pm5.49$ & $78.65\pm5.49$ & 89.74 & 56.40 & 73.97 \\
PFKE (ours) & $92.25\pm3.74$ & $97.92\pm3.61$ & $84.38\pm7.81$ & 100.00 & 100.00 & 90.48 \\
NoRoleSep. & $91.76\pm1.13$ & $100.00\pm0.00$ & $73.44\pm8.12$ & 100.00 & 100.00 & 100.00 \\
\bottomrule
\end{tabular}
\end{table*}

\begin{figure}[t]
\centering
\includegraphics[width=\columnwidth]{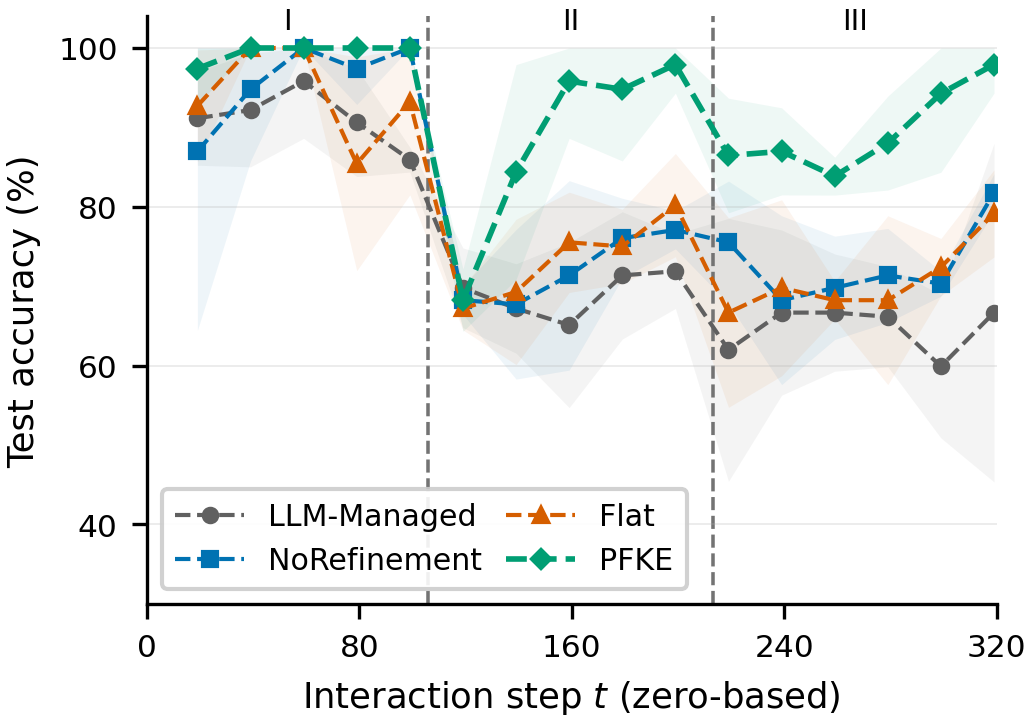}
\caption{Progressive knowledge refinement under two changes in the functional relation. Dashed vertical lines denote the evaluator-defined change times $t=106$ and $t=213$; the shaded regions show one sample SD across seeds. PFKE restores prediction performance as it acquires and validates finer-grained knowledge.}
\label{fig:ver_refinement}
\end{figure}

Table~\ref{tab:ver_refinement} shows that PFKE attains an average test accuracy of 92.25\%, compared with 79.79\% for NoRefinement and 78.94\% for Flat. The final gain over NoRefinement is 16.15 percentage points (pp). Importantly, the improvement is not obtained by sacrificing the unchanged devices. PFKE achieves 100.00\% and 100.00\% accuracy in A/C and B$_1$, while its accuracy on B$_2$ is 90.48\%, versus 67.94\% without refinement. In this environment the ability to organize relations by scope is more beneficial than keeping an undifferentiated set of relations. Fig.~\ref{fig:ver_refinement} further illustrates that performance decreases after the changes and then recovers as the agent obtains new knowledge. In contrast, the alternatives recover less completely. These results support knowledge refinement as a means of increasing local predictive precision while preserving the usefulness of previously acquired knowledge.

\begin{table*}[!t]
\centering
\caption{Observed refinement events in PFKE. BA values (\%) are computed on independent complete deployment observations. Outside BA refers to the reference relation outside the proposed condition, within its parent region. Final B$_2$ and active leaves are reported once per seed. Seed 1 has 14 regional abstentions at the final checkpoint.}
\label{tab:ver_refine_trace}
\footnotesize
\setlength{\tabcolsep}{3.2pt}
\begin{tabular}{@{}lccccccccc@{}}
\toprule
Seed & Level & Proposed $t$ & Admitted $t$ & Local $n$ & Old BA & New BA & Outside BA & Final B$_2$ (\%) & Active leaves \\
\midrule
0 & 1 & 120 & 130 & 14 & 45.00 & 100.00 & 100.00 & -- & -- \\
0 & 2 & 256 & 282 & 13 & 47.62 & 100.00 & 100.00 & 100.00 & 3 \\
1 & 1 & 136 & 150 & 13 & 63.10 & 91.67 & 100.00 & -- & -- \\
1 & 2 & 168 & 194 & 13 & 66.67 & 100.00 & 75.00 & 71.43 & 2 \\
2 & 1 & 144 & 154 & 12 & 58.33 & 100.00 & 100.00 & -- & -- \\
2 & 2 & 264 & 290 & 12 & 44.44 & 100.00 & 100.00 & 100.00 & 3 \\
\bottomrule
\end{tabular}
\end{table*}

The actual knowledge traces provide further evidence beyond final accuracy (Table~\ref{tab:ver_refine_trace}). For example, in seed 0 the agent proposed the texture condition \texttt{smooth} at $t=120$ and admitted its local relation at $t=130$. On 14 independent observations inside this condition, BA increased from 45.00\% to 100.00\%, whereas the reference relation remained correct outside it. After the second change, the agent proposed a new split based on \texttt{square} at $t=256$ and validated a two-signal XOR relation at $t=282$. BA improved from 47.62\% to 100.00\% on 13 new local observations. The resulting region structure retained the original delayed-signal relation for A/C, used the newly acquired signal for B$_1$, and used the combined relation for B$_2$. This is an example of recursive knowledge development, rather than one-time classification of predefined subgroups.

All 3 seeds formed a depth-two structure, but the admitted second-level relation in seed 1 preceded the second environmental change (Table~\ref{tab:ver_refine_trace}) and subsequently lost local eligibility. Its final structure retained only 2 active leaves, and its B$_2$ accuracy was 71.43\%. The other two seeds reached complete final subgroup accuracy. Thus, independent local validation and fallback limit the effect of obsolete knowledge, but timely rediscovery after every change is not guaranteed.

\textit{Provisional knowledge and delayed admission.} The traces in Table~\ref{tab:ver_refine_trace} also show that a promising relation is not immediately treated as established knowledge. Across the 6 admitted refinements, the time from proposal to admission ranges from 10 to 26 activity steps. The independent local evidence used for these decisions was collected after the corresponding proposal, while ordinary prediction and study interactions continued. For seed 0, the nested refinement took longer to admit than the first refinement; its admission required complete common observations within the more specific condition. This demonstrates a limited but concrete form of provisional learning: candidate relations remain subject to later evidence while the agent continues its activities. It does not simulate a robot selecting physical actions whose final consequences remain unknown for prolonged periods.

\textit{Continuous discovery in a dynamic open environment.} The refinement scene isolates changes within one family. To examine broader recognition, we also simulate a stream of evolving device phenomena. At the beginning, a simple local cue is often predictive. During subsequent activities, the environment stochastically introduces new families, adds new modes to existing families, modifies existing functional relations, or retires phenomena. New signals can be accessible only from different spatial viewpoints or after waiting, and some relations require several signals. The initially predictive color cue becomes uninformative for later phenomena. Each method observes the same exogenous sequence for a seed but chooses its own views and research subjects. The evaluation tests every currently active phenomenon with an equal number of fresh instances per checkpoint, so improved recognition of one frequent object cannot conceal failures on all other active objects. This scene tests whether progressively discovered features and retained knowledge enable a wider range of phenomena to be recognized during continuous interaction.

The \emph{Continual} baseline (ContinualLearning) updates a neural predictor from observed experiences without LLM-based feature discovery. \emph{LLM-Feature} (LLMFeatureDiscovery) uses the LLM to discover features from observations and progressively augments its learner. \emph{LLM-Active} (LLMActiveDiscovery) further selects targeted evidence-acquisition actions and monitors feature deployment. PFKE additionally develops existing relations through knowledge editing, prioritizes research subjects, manages applicable knowledge, and uses reliable relations to support neural learning. The scenario uses the same observation-cost budget, not the same realized observations.

\begin{table*}[!t]
\centering
\caption{Dynamic open environment: average and final test accuracy (mean $\pm$ SD, \%), final NN accuracy and mastered-phenomenon coverage (mean, \%).}
\label{tab:ver_open}
\footnotesize
\setlength{\tabcolsep}{3.2pt}
\begin{tabular}{@{}lcccc@{}}
\toprule
Method & Avg. & Final & NN & Coverage \\
\midrule
Continual & $66.24\pm2.67$ & $68.11\pm3.35$ & 68.11 & 30.48 \\
LLM-Feature & $73.09\pm3.36$ & $76.06\pm1.08$ & 73.46 & 49.90 \\
LLM-Active & $73.66\pm2.81$ & $76.35\pm0.97$ & 73.45 & 51.23 \\
PFKE (ours) & $80.77\pm0.82$ & $83.77\pm2.56$ & 79.32 & 61.88 \\
\bottomrule
\end{tabular}
\end{table*}

\begin{figure}[t]
\centering
\includegraphics[width=\columnwidth]{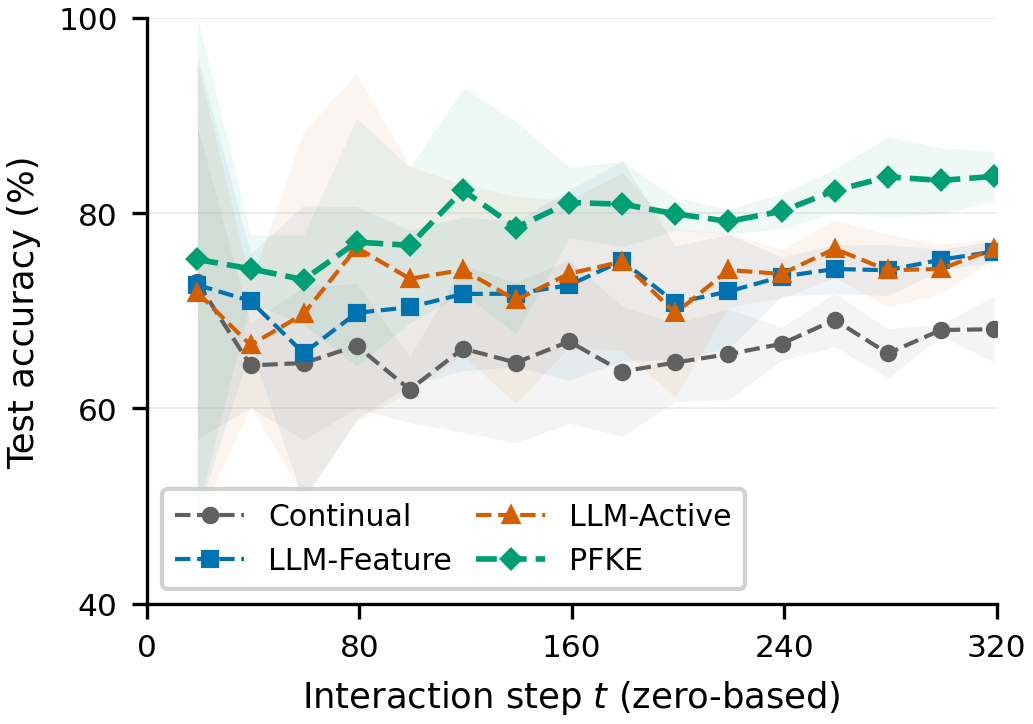}
\caption{Accuracy over successive test checkpoints in the dynamic open environment (mean and one sample SD across seeds). The set of active phenomena changes over time.}
\label{fig:ver_open}
\end{figure}

As reported in Table~\ref{tab:ver_open}, PFKE achieves 80.77\% average test accuracy, improving upon LLM-Active by 7.11 pp. Its final coverage increases from 51.23\% to 61.88\%. This means that a larger fraction of the concurrently active phenomena reaches the mastery threshold, rather than the performance gain being restricted to one particular feature. PFKE's final neural-only accuracy also exceeds LLM-Active by 5.87 pp, suggesting that acquired features contribute to subsequent model learning as well as immediate explicit prediction. Fig.~\ref{fig:ver_open} shows the progress of all methods during ongoing changes. Accuracy need not increase monotonically: newly emerging and modified phenomena alter the evaluated population. Nevertheless, PFKE retains a higher overall recognition level than the main comparison methods. The component-level analysis below qualifies the contribution of individual discovery heuristics.

\textit{Spatiotemporal extension and continued study.} The accuracy comparisons alone do not show how the agent extends its observations. Table~\ref{tab:ver_process} summarizes a post hoc analysis of the existing trajectories. For example, in the refinement scene, PFKE uses both spatial and temporal information in 93.54\% of its additional study interactions, compared with 77.71\% for LLM-Managed. The trace in seed 0 illustrates the purpose of such extension: a delayed observation supports the initial relation, a near view supports its first refinement, and the near and far views jointly support the nested XOR relation. In seed 2, the second admitted relation instead combines a delayed view with a far view. The agent therefore uses the available operations to investigate distinct spatial, temporal, and joint dependencies. These are instances of acquired evidence enabling new knowledge, not a demonstration that more observations are always preferable. Moreover, additional study is not restricted to steps with an incorrect online prediction. For PFKE, 87.71\% of study time indices in refinement and 71.88\% in the open environment coincide with a correct ordinary prediction. Study slots are scheduled for every method, so this observation supports continued investigation beyond immediate errors, but does not isolate the benefit of autonomous non-error-triggered scheduling.

\begin{table*}[!t]
\centering
\caption{Process-level analysis of existing Experiment~1 trajectories (equal-seed mean, \%). Joint: records with both spatial and temporal information, including the combined far-and-delayed action. Correct-study: study time indices with a correct online prediction divided by all distinct study time indices. Corrected and Spoiled: fractions of all ordinary test records in which hybrid application respectively corrects a neural-only error or changes a correct neural-only prediction to an error.}
\label{tab:ver_process}
\footnotesize
\setlength{\tabcolsep}{3.2pt}
\begin{tabular}{@{}llccccc@{}}
\toprule
Scene & Method & Online joint & Study joint & Correct-study & Corrected & Spoiled \\
\midrule
Refinement & LLM-Managed & 95.62 & 77.71 & 71.25 & 6.51 & 1.60 \\
 & NoRefinement & 97.40 & 93.44 & 74.79 & 4.13 & 1.46 \\
 & PFKE (ours) & 99.27 & 93.54 & 87.71 & 12.79 & 1.20 \\
Open env. & LLM-Active & 91.04 & 91.88 & 68.75 & 3.41 & 0.50 \\
 & NoJointDisc. & 95.62 & 96.35 & 73.33 & 10.20 & 2.34 \\
 & PFKE (ours) & 92.50 & 93.02 & 71.88 & 8.03 & 2.85 \\
\bottomrule
\end{tabular}
\end{table*}

\textit{Multi-feature application and reliability.} To complement the feature-composition results, we compare the hybrid and neural-only predictions on identical acquired test observations. In the refinement scene, explicit knowledge application in PFKE changes 12.79\% of all test records from a neural-only error to a correct hybrid prediction, but changes 1.20\% in the opposite direction (Table~\ref{tab:ver_process}). Without refinement, these fractions are 4.13\% and 1.46\%, respectively. The comparison shows a greater net contribution from explicit knowledge when applicability conditions are developed. In the open environment, however, incorrect overrides still occur. In addition, the rule-selection mechanism can abstain: in seed 1 of refinement, the final test set contains 14 recorded regional abstentions (Table~\ref{tab:ver_refine_trace}), where the system falls back to neural prediction rather than applying an ineligible or unavailable rule. These results support selective application and the need to maintain reliable knowledge scopes. They do not directly measure agreement between multiple independent explicit relations: a composed relation is not itself cross-verification, and the logged prediction differences do not isolate the contribution of a sequential confirmation strategy. The latter requires a separate comparison of confirmation policies, which is outside the present evaluation.

\subsection{Retrospective and Recursive Knowledge Propagation}
\label{subsec:verification_propagation}
\textit{Retrospective reinterpretation of experiences.} We first investigate whether newly acquired knowledge allows a robot to recognize mistakes in previously stored experiences without repeatedly examining its entire history. The robot has an archive of 2000 historical observations obtained when only a local cue was available for its original predictions. The archive spans many observable device families; a subset has a functional state that can be determined from a previously insufficiently understood sensor signal, while the remaining families act as unrelated records. Some historical outcomes or necessary sensor observations are missing. At intervals of 32 activities, a common source experiment reveals and independently validates a sensor--function relation for one eligible family. Each method can subsequently examine historical records and, when possible, confirm the original outcome. A record is counted as recoverable by the evaluator only if its family has received a source relation, the required sensor observation exists, the original prediction was incorrect, and its outcome is available or can be recovered through the simulated recheck. This definition excludes intrinsically unconfirmable mistakes. Source relations are supplied equally to all methods through controlled labeled observations; the source experiment uses disjoint construction and validation subsets. No LLM discovery is required in this experiment. Each method is allocated four historical review slots per activity.

\emph{Periodic} (PeriodicErrorReview) periodically searches the remaining archive for records inconsistent with available relations. \emph{Indexed} (IndexedPeriodicReview) uses family indexing to narrow the periodic search; it is a stronger baseline than a full archive scan. \emph{NoRetrospection} retains ordinary review/replay and access to new source information but omits knowledge-triggered scheduling of historical inconsistencies. PFKE indexes experiences by the observed family and directly reopens relevant records when a new source relation becomes available, prioritizing inconsistencies with the original prediction. Historical outcomes are confirmed before mistakes are recorded as corrected. The key question is whether the time at which knowledge is acquired can guide reinterpretation more efficiently than periodic review.

\begin{table}[t]
\centering
\caption{Retrospective reinterpretation: mean historical-error recall (\%), confirmed errors, counted search operations, and final recognition accuracy (\%). PFKE confirms 481 of 481 evaluator-defined recoverable errors across seeds.}
\label{tab:ver_retro}
\footnotesize
\setlength{\tabcolsep}{3.2pt}
\begin{tabular}{@{}lrrrr@{}}
\toprule
Method & Recall & Errors & Operations & Final \\
\midrule
Periodic & 95.04 & 152.00 & 84870.67 & 99.48 \\
Indexed & 95.35 & 152.67 & 23395.00 & 96.35 \\
NoRetrospection & 41.59 & 66.33 & 22000.00 & 99.48 \\
PFKE (ours) & 100.00 & 160.33 & 3190.67 & 100.00 \\
\bottomrule
\end{tabular}
\end{table}

Table~\ref{tab:ver_retro} shows that PFKE recovers all eligible historical errors: 481 out of 481 recoverable errors across seeds, yielding 100.00\% mean recall. The periodic and indexed comparisons reach 95.04\% and 95.35\%, respectively. PFKE requires only 3190.67 search operations on average, a reduction of 86.36\% relative to the indexed baseline. NoRetrospection recovers only 66.33 errors on average. Hence, indexing alone does not explain the benefit: triggering review when a specific new relation is acquired helps direct the limited review budget toward relevant mistakes. The comparison isolates retrieval and reinterpretation; the counted operations are not a wall-clock speedup, and the result does not imply recovery of unobservable or unconfirmable errors. More broadly, a new relation can also enrich an earlier experience that was correctly classified but incompletely understood. The present metric deliberately counts confirmable historical mistakes rather than assigning a ground-truth score to the completeness of an earlier understanding. It therefore verifies one measurable form of retrospective knowledge development, not every possible reinterpretation of past experience.

\textit{Analogical propagation and knowledge evolution.} The second propagation scenario tests whether a robot can reuse a known relation for new objects, detect inappropriate transfer, and develop further knowledge from counterexamples. A common source object exhibits a validated Boolean relation between two functional signals. New target objects arrive sequentially, with their own signal identities and viewpoints. Some share the source relation (including objects with different superficial attributes), some require a different Boolean operator, and some additionally require a third context signal. For a conditional target, the functional state is given by $y=f(a,b)\oplus c$, where $f$ is the source operator and $c$ is a newly relevant context signal. The target's actual expression is hidden. Observable role metadata (input, response, and context indicators) can be acquired from sensor records; it does not specify the correct operator or the target's required views in advance. The agent must map previously learned roles to observed target signals and verify the proposed relation on actual target evidence. A relation that fails can be edited by adding, replacing, or combining observed features or modifying the operator. Accepted role-based relations can then become new sources for other objects. This makes propagation a cycle of reuse, counterexample analysis, development, and further reuse, rather than direct copying of a source rule.

\emph{LLM-Reactive} (LLMReactivePropagation) is supplied with the common source observations and previously validated knowledge and can propose new relations through the LLM; it lacks the proposed automatic role-remapping agenda and explicit counterexample-driven editing. \emph{NoAnalogy} disables the automatic propagation agenda but retains the full method's local discovery and editing. \emph{NoEvolution} retains automatic role mapping and knowledge reuse but disables the explicit failed-parent editor and its contrastive prompt. PFKE uses both. Each method obtains one online observation, one study observation and two validation/calibration observations per activity, with a separate neural predictor for each target. The source relation itself is inferred from a common set of 64 labeled observations, half for construction and half for independent validation. No method receives the true target relation. All targets seen so far are evaluated at each test checkpoint.

\begin{table*}[!t]
\centering
\caption{Cross-object propagation: overall accuracy (mean $\pm$ SD, \%), final NN and object-stratum accuracy (mean, \%), and mean numbers of accepted and recursive relations.}
\label{tab:ver_analogy}
\footnotesize
\setlength{\tabcolsep}{3.2pt}
\begin{tabular}{@{}lcccccccc@{}}
\toprule
Method & Avg. & Final & NN & Similar & Counterex. & Conditional & Accepted & Recursive \\
\midrule
LLM-Reactive & $67.01\pm3.71$ & $65.38\pm3.13$ & 56.83 & 71.05 & 69.11 & 49.92 & 9.67 & 0.00 \\
NoAnalogy & $75.26\pm5.61$ & $68.89\pm3.35$ & 59.02 & 75.46 & 61.38 & 63.93 & 14.00 & 0.00 \\
NoEvolution & $77.21\pm2.27$ & $72.31\pm1.26$ & 61.15 & 84.57 & 69.87 & 49.06 & 13.67 & 6.67 \\
PFKE (ours) & $85.68\pm0.81$ & $81.12\pm1.25$ & 64.59 & 84.82 & 70.83 & 85.26 & 17.33 & 9.67 \\
\bottomrule
\end{tabular}
\end{table*}

As shown in Table~\ref{tab:ver_analogy}, PFKE achieves 85.68\% average accuracy, an improvement of 18.67 pp over LLM-Reactive. Removing the automatic analogy mechanism reduces final accuracy to 68.89\%, indicating that reuse of previously acquired relations helps recognition of newly encountered objects. The most informative comparison concerns the conditional targets: accuracy rises from 49.06\% without the editing mechanism to 85.26\% with it (a gain of 36.20 pp). On these targets, mapping the original two-role relation alone is inadequate; new evidence is needed to identify the additional context dependency. Similar-object accuracy is almost unchanged by removing evolution, while the difference on counterexamples is modest. Thus, the principal benefit of explicit knowledge evolution is not indiscriminate transfer, but the ability to develop a source relation when it does not fully explain a more complex target. PFKE also produces 9.67 recursive discoveries on average, compared with 6.67 without editing. This indicates that knowledge acquired during propagation can serve as a source for subsequent discovery, rather than terminating after the first application. The experiment evaluates role-based transfer in a controlled structured environment; it does not establish arbitrary semantic or cross-domain analogical reasoning.

\subsection{Knowledge Reuse for Future Tasks}
\label{subsec:verification_future}
This experiment examines whether knowledge that is not immediately needed for a current task can become useful later. Initially, the robot performs a shape-based sorting task while interacting with devices whose functional signals arise at different times. In addition to sorting outcomes, the robot can acquire device responses from a rear view. Those responses are noisy observations of functional states; the identities and input dependencies of later relevant signals are not given in advance. A device-specific functional prediction task is randomly selected from the encountered phenomena and revealed at step index 213. At that point the robot must infer the functional state from available observations, rather than continuing the original sorting task. No labeled training sample for the newly revealed task is supplied before zero-shot evaluation. A relation learned from earlier observations can help if its target corresponds to the newly specified functional response. An inverse relation is admitted for prediction only if independent pre-task joint observations support its reverse direction, rather than assuming logical reversibility. After zero-shot evaluation, normal labeled interactions with the new task resume.

We compare PFKE with \emph{ErrorDriven}, which invokes LLM-based reflection in response to prediction errors; LLM-Reactive (LLMReactivePropagation), which can reuse previous LLM-discovered knowledge; and \emph{NoPropagation}, which disables the proposed knowledge propagation and associated retrospective reuse while retaining other PFKE components. All methods are evaluated before new-task training and after continuing interaction. The mean test metric spans both the initial and future tasks; the final and early metrics specifically describe the future task.

\begin{table*}[!t]
\centering
\caption{Future-task adaptation: zero-shot, average and final accuracy (mean $\pm$ SD, \%), early accuracy, final NN accuracy and actual zero-shot prior-use rate (mean, \%).}
\label{tab:ver_future}
\footnotesize
\setlength{\tabcolsep}{3.2pt}
\begin{tabular}{@{}lcccccc@{}}
\toprule
Method & Zero-shot & Early & Avg. & Final & NN & Prior use \\
\midrule
ErrorDriven & $54.69\pm1.56$ & 56.67 & $87.63\pm4.03$ & $86.46\pm3.25$ & 84.90 & 0.00 \\
LLM-Reactive & $54.69\pm1.56$ & 66.67 & $90.33\pm4.00$ & $83.85\pm17.28$ & 77.08 & 0.00 \\
NoPropagation & $54.69\pm1.56$ & 50.00 & $86.88\pm4.96$ & $86.46\pm11.83$ & 80.21 & 0.00 \\
PFKE (ours) & $63.54\pm14.00$ & 65.00 & $93.26\pm1.89$ & $95.31\pm8.12$ & 86.98 & 33.33 \\
\bottomrule
\end{tabular}
\end{table*}

\begin{table}[t]
\centering
\caption{Zero-shot prior-use trace by seed. The calibration columns give the number of pre-task joint observations and BA (\%) for the eligible inverse relation.}
\label{tab:ver_future_trace}
\footnotesize
\setlength{\tabcolsep}{3.2pt}
\begin{tabular}{@{}lrrrrr@{}}
\toprule
Seed & NoProp. (\%) & PFKE (\%) & Use (\%) & $n$ & BA \\
\midrule
0 & 56.25 & 56.25 & 0.00 & -- & -- \\
1 & 53.12 & 79.69 & 100.00 & 29 & 78.81 \\
2 & 54.69 & 54.69 & 0.00 & -- & -- \\
\bottomrule
\end{tabular}
\end{table}

Table~\ref{tab:ver_future} shows that PFKE attains 63.54\% zero-shot accuracy, compared with 54.69\% without propagation. Table~\ref{tab:ver_future_trace} shows that actual prior use occurs in 1 of the 3 seeds. In that trajectory (seed 1), the agent calibrates a reverse predictive relation on 29 pre-task joint observations, obtains BA of 78.81\%, and applies the relation in zero-shot prediction. Its accuracy is 79.69\% versus 53.12\% for NoPropagation in the same seed. In the other seeds, there is no qualifying relation and the zero-shot predictions do not benefit from historical reuse. This distinguishes the ability to exploit relevant validated knowledge from an assumption that the agent always anticipates a future task. In addition, LLM-Reactive has slightly higher early accuracy than PFKE (Table~\ref{tab:ver_future}); the initial benefit is therefore not uniform across evaluation stages.

After continued interaction, PFKE reaches 95.31\% final accuracy, 8.85 pp above NoPropagation, and its final neural-only accuracy is 86.98\%, compared with 80.21\% without propagation. Thus, the knowledge reuse mechanism can contribute to future learning even when zero-shot knowledge is unavailable, through the full process of acquiring, refining, and learning task-relevant relations. The zero-shot results, however, provide conditional rather than universal evidence for anticipation of unknown tasks.

\subsection{Component Analysis and Computational Cost}
\label{subsec:verification_ablation}
The preceding experiments include targeted ablations of refinement, retrospective review, analogy, explicit evolution, and propagation. To examine additional components without adding distinct scenarios, we remove role separation, the comparison of an edited candidate against the strongest existing relation, and scheduled joint-view exploration. \emph{NoRoleSep.} (NoRoleSeparation) couples the selection of knowledge for direct prediction, feature representation, and acquisition rather than allowing these roles to be evaluated separately. \emph{NoBestComp.} (NoBestComparison) disables the additional comparison of an evolving candidate with reliable existing knowledge, while retaining other candidate screening and validation. \emph{NoJointDisc.} (NoJointDiscovery) removes the dedicated joint-view discovery slots, without removing all active acquisition. These are implemented ablations of complete policies; their learning and observation trajectories may consequently diverge.

\begin{table*}[!t]
\centering
\caption{Additional component ablations. Accuracy (\%) is reported as mean or mean $\pm$ SD; materials and validated edited relations are mean counts. Coverage applies only to the dynamic open environment.}
\label{tab:ver_ablation}
\footnotesize
\setlength{\tabcolsep}{3.2pt}
\begin{tabular}{@{}llcccccc@{}}
\toprule
Scene & Method & Avg. & Final & NN & Materials & Edited & Coverage (\%) \\
\midrule
Refinement & NoRoleSep. & $91.76\pm1.13$ & 100.00 & 73.44 & 320.67 & 3.33 & -- \\
 & PFKE (ours) & $92.25\pm3.74$ & 97.92 & 84.38 & 156.67 & 2.33 & -- \\
Open env. & NoBestComp. & $82.54\pm2.35$ & 87.46 & 81.50 & 88.00 & 23.67 & 76.25 \\
 & NoJointDisc. & $84.24\pm1.37$ & 87.48 & 79.59 & 100.67 & 7.00 & 76.04 \\
 & NoRoleSep. & $78.92\pm2.66$ & 81.08 & 74.35 & 96.67 & 3.67 & 60.63 \\
 & PFKE (ours) & $80.77\pm0.82$ & 83.77 & 79.32 & 87.33 & 9.67 & 61.88 \\
\bottomrule
\end{tabular}
\end{table*}

\begin{table*}[!t]
\centering
\caption{Resource use per trajectory (mean). Tokens and final model parameters are in thousands; observation cost is cumulative simulated cost of non-test interactions, with source-specific protocols. Updates include auxiliary-model gradient steps where applicable.}
\label{tab:ver_cost}
\footnotesize
\setlength{\tabcolsep}{3.2pt}
\begin{tabular}{@{}llrrrrr@{}}
\toprule
Scene & Method & LLM calls & Tokens (k) & Updates & Obs. cost & Params (k) \\
\midrule
Refinement & LLM-Managed & 40.00 & 154.53 & 632.00 & 12418.00 & 614.51 \\
 & NoRefinement & 38.00 & 239.63 & 632.00 & 12246.67 & 368.34 \\
 & PFKE (ours) & 36.67 & 237.75 & 632.00 & 12098.33 & 441.39 \\
 & NoRoleSep. & 36.67 & 233.89 & 632.00 & 12193.67 & 399.12 \\
Open env. & LLM-Active & 40.00 & 130.44 & 632.00 & 12670.33 & 116.17 \\
 & PFKE (ours) & 40.00 & 149.10 & 632.00 & 12741.33 & 272.90 \\
 & NoBestComp. & 40.00 & 155.20 & 632.00 & 12839.67 & 387.01 \\
 & NoJointDisc. & 39.67 & 153.38 & 632.00 & 12713.33 & 269.30 \\
Analogy & LLM-Reactive & 40.00 & 158.78 & 632.00 & 8569.00 & 1980.88 \\
 & PFKE (ours) & 40.00 & 195.96 & 632.00 & 8554.00 & 1982.42 \\
Future & ErrorDriven & 13.33 & 43.92 & 632.00 & 10761.67 & 291.86 \\
 & LLM-Reactive & 39.00 & 143.54 & 632.00 & 10908.00 & 691.15 \\
 & NoPropagation & 38.33 & 188.85 & 632.00 & 10824.33 & 657.63 \\
 & PFKE (ours) & 37.67 & 196.52 & 630.67 & 10544.33 & 585.78 \\
\bottomrule
\end{tabular}
\end{table*}

Table~\ref{tab:ver_ablation} shows that role separation improves final neural-only accuracy in both scenes. In refinement, it increases this measure from 73.44\% to 84.38\%, although the coupled-role ablation achieves higher final hybrid accuracy. PFKE generates 156.67 knowledge-derived training examples on average, compared with 320.67 in the ablation. More generated examples alone therefore do not imply better neural learning. Since the feature set, model capacity, and composition of training examples also differ, the comparison supports role separation as a whole rather than attributing the gain to sample count alone.

The open-environment ablations reveal limitations of two auxiliary heuristics. NoBestComp. obtains 82.54\% average accuracy and 23.67 validated edited relations, versus 80.77\% and 9.67 in PFKE. The additional comparison with existing knowledge may therefore reject some useful candidates. NoJointDisc. also outperforms PFKE in average accuracy (84.24\% versus 80.77\%). As Table~\ref{tab:ver_process} shows, removing the dedicated joint-discovery slots does not remove joint observations: NoJointDisc. obtains joint information in 96.35\% of study interactions versus 93.02\% for PFKE. Under a finite observation budget, the scheduling of particular combinations can compete with more immediately useful evidence acquisition. The observed difference concerns the current scheduling policy, not a comparison between access to multiple views and access to only one view. Both observations identify limitations of the current scheduling and screening policies, rather than disproving the value of active discovery or knowledge evolution generally. The results do not establish a positive contribution from every auxiliary mechanism in every environment.

Table~\ref{tab:ver_cost} reports resource use for representative comparisons. PFKE and NoRefinement use the same gradient-update count in the refinement experiment and similar LLM and observation budgets; the better recognition results are not obtained by increasing the number of gradient steps. In analogy, PFKE and LLM-Reactive each make 40 reflection calls and perform 632 gradient updates, with mean non-test observation costs of 8554.00 and 8569.00, respectively. Conversely, ErrorDriven uses substantially fewer LLM calls in the future scene, and the model sizes and reported token costs vary across methods. The counters report reflection calls, not HTTP retry attempts; token counts sum provider-reported prompt and completion usage in the recorded calls. Symbolic candidate generation and evaluation also incur additional computation, which is not accounted for by the gradient-update budget. The results should consequently be interpreted as gains under bounded interaction and learning opportunities, not claims of equal FLOPs or universal computational savings.

Overall, the experiments support three central properties of PFKE: incremental development of increasingly precise knowledge scopes while preserving useful prior relations; propagation of newly acquired knowledge to past and other experiences, with further evolution when transfer is insufficient; and reuse of validated knowledge to facilitate subsequent learning. They also expose remaining limitations: the learned local hierarchy may lag behind additional environmental changes, historical knowledge does not always anticipate the future task, and the benefit of specific exploration or candidate-pruning heuristics is context-dependent. Finally, the scenarios use structured observations and dedicated task-specific experimental kernels, not an end-to-end physical robotic system; cross-object propagation does not implement arbitrary transfer of an entire refinement tree. The reported results therefore substantiate the mechanisms within the tested procedural settings. In relation to the broader model, the process analysis provides direct evidence of spatial and temporal acquisition, continued study even on correct-prediction steps, the benefits and risks of explicit knowledge application, and the delayed admission of provisional relations. It provides only indirect evidence for multi-feature cross-confirmation, and no direct evidence for general physical action planning with prolonged or permanently missing outcome feedback. Autonomous acquisition of new physical sensing skills, risk-sensitive sequential confirmation, and enrichment of correctly recognized historical experiences beyond error correction remain distinct questions for future evaluation. No claim of comprehensive understanding follows from successful task prediction.

\section{Conclusion} \label{sec_conclusion}
This paper proposed a Progressive Feature and Knowledge Evolution 
(PFKE) framework for autonomous robots to continuously understand 
complex and evolving external worlds. Rather than assuming a fixed 
feature space or complete prior knowledge, PFKE enables robots to 
progressively discover, replace, combine, and refine knowledge through 
continuous interaction and spatiotemporal exploration. Newly acquired 
knowledge is propagated to historical experiences, analogous objects, 
and future tasks, while emerging counterexamples stimulate further 
knowledge evolution. The integration of large language model reasoning 
and small-model learning enables accumulated knowledge to support both 
current activities and subsequent learning. Experimental results 
demonstrated the effectiveness of PFKE in progressive knowledge 
refinement, retrospective reinterpretation, recursive knowledge 
propagation, and future task adaptation. Future work will investigate 
more complex physical environments, adaptive multi-feature 
cross-verification, and continuous learning under prolonged or 
incomplete outcome feedback.

% \section*{Acknowledgment}
% The authors thanks th.

\ifCLASSOPTIONcaptionsoff
  \newpage
\fi

\bibliographystyle{IEEEtran}
\bibliography{ref}


\begin{IEEEbiography}{Hong Su}
  received the MS and PhD degrees, in 2006 and 2022, respectively, from Sichuan University, Chengdu, China. He is currently a researcher of Chengdu University of Information Technology Chengdu, China. His research interests include LLM and autonomous robots.
\end{IEEEbiography}


%\vfill


\end{document}